\documentclass[10pt,twocolumn,letterpaper]{article}

\usepackage[pagenumbers]{cvpr} % To force page numbers, e.g. for an arXiv version

\usepackage{float}
\usepackage{capt-of}
\usepackage{graphicx}
\usepackage{amsmath}
\usepackage{amssymb}
\usepackage{booktabs}
\usepackage{enumitem}
\usepackage{xcolor}
\usepackage{colortbl}
\definecolor{cvprblue}{rgb}{0.21,0.49,0.74}
\definecolor{rankone}{RGB}{255,120,120}
\definecolor{ranktwo}{RGB}{255,180,120}
\definecolor{rankthree}{RGB}{255,220,140}
\newcommand{\rankkey}{{\setlength{\fboxsep}{1.2pt}\colorbox{rankone}{first}, \colorbox{ranktwo}{second}, \colorbox{rankthree}{third}}}
\usepackage[pagebackref,breaklinks,colorlinks,allcolors=cvprblue]{hyperref}

\def\confName{CVPR}
\def\confYear{2027}

\title{\texorpdfstring{\ours}{GenMap}: Scaling Feed-Forward 3D Reconstruction \\with Video Generative Priors}

\author{%
Qi Wu \qquad Tarasha Khurana\textsuperscript{*} \qquad Deva Ramanan \qquad Khiem Vuong\\
Carnegie Mellon University\\
{\normalsize \url{https://gen-map.github.io}}
}

\newcommand{\ours}{\textsc{GenMap}}

\begin{document}
% \maketitle

\twocolumn[{%
    \renewcommand\twocolumn[1][]{#1}%
    \maketitle
    \vspace{-23pt}
    \begin{minipage}{\textwidth}
        \centering
        \includegraphics[width=\linewidth]{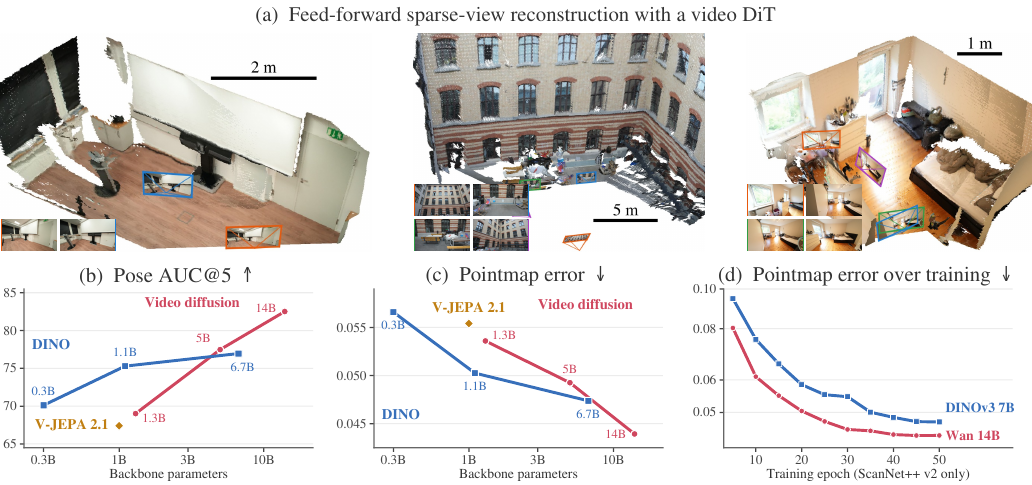}
        \captionof{figure}{%
            \textbf{Feed-forward 3D reconstruction with a video diffusion backbone.}
            \textbf{(a)} From sparse, unposed images, our model predicts depth, cameras and metric scale in one
            forward pass.
            \textbf{(b, c)} Under the same post-training data and supervision (ScanNet++ v2), video generative backbones improve much
            faster with size than DINO. V-JEPA 2.1 provides a non-generative video baseline at 1B parameters.
            \textbf{(d)} The 14B model leads DINOv3-7B at every evaluated epoch. 
        }
        \label{fig:scaling_teaser}
    \end{minipage}
    \vspace{1em}
}]

\begingroup
\renewcommand{\thefootnote}{\fnsymbol{footnote}}
\footnotetext[1]{Work done while at Carnegie Mellon University.}
\endgroup

\begin{abstract}

Most multi-view feed-forward 3D reconstruction models build on image encoders pretrained through self-distillation (e.g., DINO). We show that video diffusion models offer a stronger foundation for scaling 3D reconstruction, delivering greater gains in geometric accuracy as pretrained model capacity increases. Video generation provides scalable self-supervision for learning relationships across observations, but transferring these priors to multi-view geometric prediction requires an effective architecture. We introduce \ours{}, a feed-forward model that combines pretrained video diffusion transformers with direct geometric decoding to jointly predict scene geometry, camera poses, intrinsics, and metric scale from sparse, unposed images in a single forward pass.
Using the same training data, geometric supervision, and training schedule, video diffusion backbones ranging from 1.3B to 14B parameters exhibit substantially steeper accuracy improvements than DINO-initialized MapAnything models spanning 0.3B to 6.7B.
After further training on the same datasets as MapAnything (Apache), our 14B model achieves the best pointmap accuracy in MapAnything's published benchmark, surpassing VGGT-$\Omega$, Depth Anything 3, and MapAnything in both two- and four-view reconstruction.
It reduces average pointmap error by over 30\% relative to MapAnything (Apache) while seeing substantially fewer training images. These results establish video generative pretraining as a practical foundation for scaling feed-forward 3D reconstruction.
\end{abstract}

\section{Introduction}
Recent advances in feed-forward 3D reconstruction have made it possible to robustly recover scene geometry and cameras from a handful of unposed images in a single forward pass~\cite{wang2024dust3r,leroy2024grounding,wang2025vggt,keetha2026mapanything,wang2026pi,lin2025depth}.
Scaling these systems offers a promising path to achieve better accuracy, as demonstrated by VGGT-$\Omega$~\cite{wang2026vggt-omega} through increased model capacity and training data.
Most of these models, however, start from the same pretrained backbone: an image encoder trained with self-distillation, typically DINO~\cite{oquab2023dinov2,simeoni2025dinov3}.
As reconstruction models grow, this raises a central question: which pretrained backbone translates additional capacity into the greatest gains in geometric accuracy?

We argue that video diffusion models offer a stronger foundation for scaling feed-forward 3D reconstruction.
These models already learn representations that capture relationships across changes in viewpoint, appearance, and motion, providing useful priors for multi-view geometric reasoning.
Video generation provides a scalable source of self-supervision for learning these relationships without explicit 3D annotations, supporting pretrained models beyond ten billion parameters~\cite{wan2025wan,yang2025cogvideox,agarwal2026cosmos,minimax2026h3}.
Recent probing work also shows that their frozen features encode substantial geometry and camera information~\cite{huang2026much}.
This opens a route to scaling reconstruction through the growing capacity of video generators: reconstruction models built on them could therefore keep improving as video models grow, even with a fixed amount of 3D supervision.

Realizing this potential requires adapting models pretrained for video denoising to predict precise, mutually consistent geometry from sparse, unordered input images.
We introduce \ours{}, a feed-forward model built on a pretrained video diffusion transformer that jointly predicts scene geometry, camera poses, intrinsics, and metric scale from sparse, unposed images in a single forward pass (\cref{fig:method}).
We are inspired by recent work that similarly repurposes video diffusion models for geometry prediction~\cite{zhu2025aether,sun2025unigeo,wang2026video}, but we find it crucial to rethink the role of the video VAE for dense prediction with multi-view image inputs. Many prior methods reuse the pre-trained video encoder and decoder, but we train custom decoders that produce a geometry prediction for each input pixel without any temporal subsampling. 
Our experiments show that such design choices significantly improve depth and pointmap accuracy. We also compare direct regression to generative objectives, finding that iterative generation can sharpen depth boundaries but reduces overall accuracy.

Our evaluation combines controlled scaling experiments with comparisons against state-of-the-art feed-forward methods on a published multi-view reconstruction benchmark.
We study scaling with reconstruction architectures suited to each pretrained representation: \ours{} for video diffusion and MapAnything~\cite{keetha2026mapanything} for DINO.
MapAnything provides a strong DINO-based comparison because it initializes both image encoding and multi-view attention from DINO, making extensive use of its pretrained representations.
This provides a strong counterpart to our architecture for video diffusion, with a shared factored geometric representation and training objective providing a common basis for comparing the two backbone families.

Our experiments demonstrate the greater returns from scaling video generative backbones.
We train both backbone families on ScanNet++ v2~\cite{yeshwanth2023scannet++} using the same data, geometric supervision, and training schedule.
The study spans video diffusion from 1.3B to 14B parameters and DINO backbones from 0.3B to 6.7B (\cref{tab:backbones}).
We also evaluate V-JEPA 2.1~\cite{mur2026v} (1B) within our architecture as a non-generative video baseline.
DINO is competitive or stronger at around one billion parameters, but its gains diminish beyond that: most of its improvement occurs between 0.3B and 1.1B, with more modest gains up to 6.7B.
Video diffusion delivers substantially larger and more sustained gains as model capacity increases (\cref{fig:scaling_teaser}b,c).
These results favor video diffusion as a pretrained foundation for scaling feed-forward 3D reconstruction.

Beyond the controlled study, we further train the 14B model on the six datasets used by MapAnything (Apache).
Following MapAnything's published evaluation protocol~\cite{keetha2026mapanything}, \ours{} achieves \emph{state-of-the-art} pointmap accuracy for two- and four-view reconstruction averaged over ETH3D, ScanNet++ v2, and TartanAirV2-WB, surpassing VGGT-$\Omega$~\cite{wang2026vggt-omega}, Depth Anything 3~\cite{lin2025depth}, and MapAnything~\cite{keetha2026mapanything} (\cref{tab:sota}).
Trained on the same six datasets as MapAnything (Apache) but under a substantially smaller data budget, \ours{} reduces average pointmap error by over 30\% and improves every reported pointmap, pose, and depth metric.
Together, these benchmark results and controlled scaling experiments demonstrate that video generative priors can support accurate, practical feed-forward reconstruction. As larger open-source video generation models continue to emerge, we expect generative backbones to become the de facto standard for geometry prediction.

In summary, our contributions are:
\begin{itemize}[nosep,leftmargin=*]
    \item We introduce \ours, a feed-forward reconstruction architecture that converts pretrained video diffusion priors into predictions of scene geometry, camera poses, intrinsics, and metric scale from sparse, unposed images.
    \item We demonstrate substantially greater gains from scaling video generative backbones than from DINO-initialized reconstruction models under the same post-training data, geometric supervision, and training schedule.
    \item Our best average pointmap accuracy on a standard benchmark highlights the potential of video generative backbones as a scalable foundation for geometry prediction.
\end{itemize}

\section{Related Work}
\paragraph{Feed-Forward 3D Reconstruction.}
DUSt3R~\cite{wang2024dust3r} formulates reconstruction as pointmap regression from image pairs, inspiring work on dense matching~\cite{leroy2024grounding}, multi-view reconstruction~\cite{yang2025fast3r,tang2025mv,cabon2025must3r}, and streaming scene reconstruction~\cite{wang20253d,wang2025continuous, chen2025long3r}.
More recent models jointly recover scene geometry and cameras from unposed images in a single forward pass~\cite{wang2025vggt,wang2026pi,keetha2026mapanything,lin2025depth, zhang2025flare,liu2025worldmirror}, while further efforts improve efficiency for large image collections~\cite{elflein2026vggttt, wang2026flashvggt} and reconstruction accuracy through model and data scaling~\cite{wang2026vggt-omega}.
Many of these reconstruction models build on image encoders pretrained through self-distillation, typically DINO~\cite{oquab2023dinov2,simeoni2025dinov3}.
VGGT~\cite{wang2025vggt} processes DINO features with an alternating-attention transformer, whereas MapAnything~\cite{keetha2026mapanything} and Depth Anything 3~\cite{lin2025depth} reuse DINO-pretrained blocks for cross-view processing.
VGGT-$\Omega$~\cite{wang2026vggt-omega} further scales reconstruction with efficient attention, expanded training data, and self-supervision on unlabeled videos.
These advances demonstrate the value of adapting image-pretrained representations to multi-view geometry.
Our work explores a different pretrained foundation: video diffusion transformers, whose attention layers already learn relationships across observations through large-scale generative self-supervision.
We fine-tune this pretrained attention structure and combine it with direct geometric decoding for 3D reconstruction from sparse, unposed images.

\vspace{-10pt}
\paragraph{Video Diffusion for Geometric Prediction.}
Video generation provides large-scale self-supervision for learning relationships across observations, motivating the adaptation of pretrained video diffusion models to sparse novel view synthesis~\cite{wu2026framecrafter, ren2025gen3c, yu2024viewcrafter}, video depth estimation~\cite{hu2025depthcrafter,wang2026video,zhu2025aether, shao2025learning, yang2025depth}, pose estimation~\cite{jang2026rays, cai2025can},  static or dynamic scene reconstruction~\cite{jiang2025geo4d, sun2025unigeo, xu2025geometrycrafter, xia2026gen4p, zhu2026motioncrafter}, 3D scene generation~\cite{huang2026gen3r,gao2026oneworld,zhang2026worldstereo}, and 3D tracking~\cite{zhang2026proxypose,nam2026trackcraft3r,lan2026track4d}. 
Concurrently, Gen4P~\cite{xia2026gen4p} also runs a pretrained video generator once without denoising to predict depth, point tracks, and camera poses, but it targets densely sampled monocular video rather than sparse, unordered views. 
UniGeo~\cite{sun2025unigeo} predicts globally aligned geometric attributes through single-step VAE decoding, but does not output camera poses, intrinsics or metric scale.  GenCeption~\cite{wang2026video} shows promising scaling for text-instructed video perception, including depth and camera pose, but predicts one task at a time and does not address joint, metric reconstruction from sparse views. 
Huang \etal~\cite{huang2026much} probe frozen video features for geometry, but extract them from full video clips before selecting the queried frames, so their setup does not establish reconstruction from sparse inputs alone. 
Our model takes only sparse, unposed images and jointly predicts geometry, poses, intrinsics and metric scale in a single forward pass, allowing a direct comparison with feed-forward reconstruction methods such as VGGT~\cite{wang2025vggt} and MapAnything~\cite{keetha2026mapanything}.

\vspace{-4pt}
\section{Method}
\label{sec:method}

\begin{figure*}[ht]
    \centering
    \includegraphics[width=\textwidth]{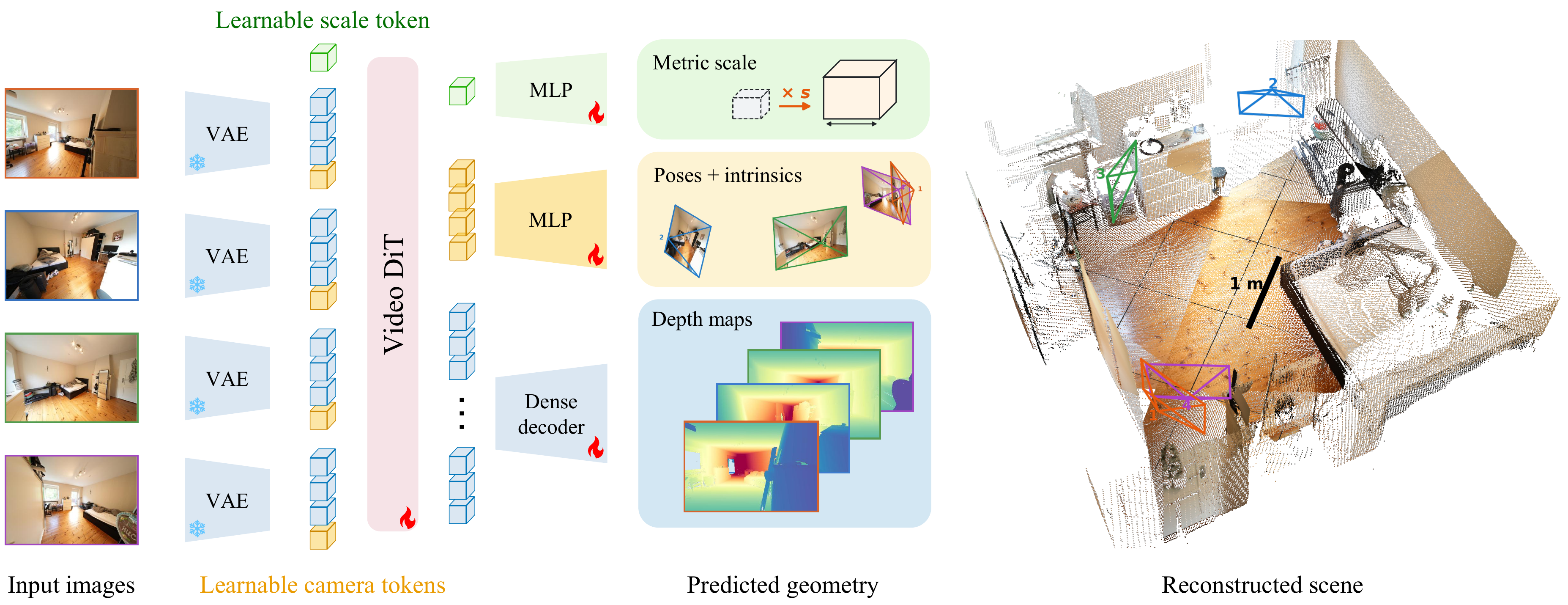}
    \vspace{-0.2in}
    \caption{\textbf{Overview of \ours{}.}
    We repurpose a pretrained video diffusion transformer as a feed-forward reconstruction model.
    Sparse, unposed images are encoded independently by a frozen video VAE and passed without added noise to the diffusion transformer, together with learnable camera and scale tokens.
    A DPT-style dense decoder predicts depth maps directly from the transformer features instead of decoding through the VAE, while MLP heads predict camera poses, intrinsics, and metric scale.
    Together, these predictions form a metric 3D reconstruction in a single forward pass, without iterative denoising.}
    \label{fig:method}
    \vspace{-12.5pt}
\end{figure*}
\vspace{-4pt}
Given $N \geq 2$ uncalibrated RGB images $\{I_i\}_{i=1}^{N}$ of a static scene, we predict, for every view, a depth map, camera intrinsics, and a pose relative to the first view, together with one scene-wide metric scale.
No intrinsics, poses, or text are needed at test time, and inference is a single forward pass without denoising iterations or optimization.
\cref{fig:method} gives an overview of our architecture.

\subsection{A Video DiT as a Multi-View Backbone}
\label{sec:method_backbone}
\paragraph{Preliminaries.}
Modern video diffusion models~\cite{wan2025wan,yang2025cogvideox} are latent diffusion models~\cite{rombach2022high}. A causal 3D VAE maps a video to a latent $\mathbf{z}_0 \in \mathbb{R}^{c \times T' \times h \times w}$, and a diffusion transformer (DiT)~\cite{peebles2023scalable} with full spatio-temporal attention is trained with flow matching~\cite{lipman2022flow} to predict the velocity $\boldsymbol{\epsilon} - \mathbf{z}_0$ from $\mathbf{z}_t = (1-t)\,\mathbf{z}_0 + t\,\boldsymbol{\epsilon}$, conditioned on $t$ and a text prompt.
Our hypothesis is that this spatio-temporal attention, which learns to maintain consistency across frames as the camera moves, can help reconstruction models relate multiple views.

\vspace{-7pt}
\paragraph{Views as frames.}
Each image is encoded \emph{independently} by the frozen VAE into a single latent frame $\mathbf{z}_i \in \mathbb{R}^{c \times 1 \times h \times w}$, and the latents are concatenated along time.
Encoding views separately avoids the temporal compression of the causal VAE, which would otherwise merge distant viewpoints into one latent and make each latent depend on the views before it~\cite{wu2026framecrafter}.
The latent video is patchified by the pretrained $1{\times}2{\times}2$ patch embedding, so each token covers a $2r{\times}2r$ pixel patch, where $r$ is the spatial downsampling factor of the VAE.
Because the token budget is crucial (\cref{sec:analysis}), we keep the number of tokens per view the same across backbones.
Wan2.2's VAE downsamples twice as much as that of Wan2.1 ($r=16$ instead of 8), so for the 5B model we upsample the inputs $2\times$ before the VAE.
This reduces the effective spatial downsampling factor from 16 to 8, matching Wan2.1 VAE without modifying its weights.
The VAE is used only on the input side: outputs are predicted and decoded directly in pixel space, 
enabling per-pixel validity masking and pointmap losses that jointly constrain depth and camera predictions.

\vspace{-7pt}
\paragraph{Single-step clean conditioning.}
We run the DiT once with timestep $t=0$, the clean end of the diffusion trajectory, where the pretrained network expects noise-free frames.
Cross-attention receives the embedding of the empty prompt.
The 3D RoPE assigns each token its view index and its spatial position, so the pretrained temporal attention becomes cross-view attention without architectural changes.
During both training and inference, we jointly process all input views without adding noise, so the DiT serves as a feature extractor for direct geometric regression.

\vspace{-7pt}
\paragraph{Camera and scale tokens.}
We append $N{+}1$ learnable tokens to the image tokens: one camera token per view and one global scale token.
Following VGGT~\cite{wang2025vggt}, camera tokens come from a two-slot bank: one embedding for the reference view and one shared by all other views.
No parameter depends on $N$, and one checkpoint handles any number of views.
A camera token takes the temporal RoPE position of its view and a learnable spatial position. The scale token is not associated with any view and also has a learnable temporal position.

\subsection{Factored Outputs and Heads}
\label{sec:method_heads}

We adopt the factored representation of MapAnything~\cite{keetha2026mapanything}. The world-frame pointmap of view $i$ is
\begin{equation}
  X_i \;=\; s \cdot \Big( \mathbf{R}_i \big( \hat{D}_i \odot R^{\text{ray}}_i \big) + \hat{\mathbf{t}}_i \Big),
  \label{eq:factored}
\end{equation}
where $\hat{D}_i$ is depth along the ray and $\hat{\mathbf{t}}_i$ the translation, both in scale-normalized units, $R^{\text{ray}}_i$ are unit ray directions, $(\mathbf{R}_i, \hat{\mathbf{t}}_i)$ is the pose relative to the first view, and $s$ is a metric scale shared by all views.

\vspace{-6pt}
\paragraph{Dense head.}
Following VGGT-$\Omega$~\cite{wang2026vggt-omega}, we use a DPT-style dense head~\cite{ranftl2021vision} to decode image-token features into full-resolution log depth, together with log confidence and non-ambiguous mask logits as in MapAnything~\cite{keetha2026mapanything}.
We adapt the upsampling factors to our token patch size.
A key choice is direct geometric decoding rather than VAE decoding.
GenCeption~\cite{wang2026video}, for example, supervises depth with an L2 loss in VAE latent space and trains its geometric tasks exclusively on synthetic data where depth is complete.
Our explicit depth predictions instead support valid-pixel masking, allowing us to train on real-world depth annotations with missing regions. 
Handling such missing annotations is less straightforward in VAE latent space.
They also enable pointmap losses that jointly supervise depth, camera parameters, and metric scale, encouraging consistent scene geometry.
We evaluate the benefits of this design choice in \cref{sec:analysis}.

\vspace{-6pt}
\paragraph{Camera and scale heads.}
The camera and scale tokens are read from the last block and decoded by two-layer MLPs into a 6D rotation~\cite{zhou2019continuity} and translation, four pinhole parameters, and $\log s$.
Ray directions follow from the predicted intrinsics, $R^{\text{ray}}_i(\mathbf{u}) \propto \mathbf{K}_i^{-1}\tilde{\mathbf{u}}$.
The last layer of each new head is zero-initialized with a bias prior (identity pose, the average training focal length, unit depth), so the new heads start from a plausible camera and depth map and do not send large gradients into the pretrained backbone early in training.

% \vspace{-3pt}
\subsection{Training}
\label{sec:method_training}

We use the same reconstruction loss as MapAnything~\cite{keetha2026mapanything}, so that both models receive the same geometric supervision for a direct comparison.
In brief, the objective combines robust geometric regression~\cite{barron2019general}, confidence-weighted pointmap supervision~\cite{wang2024dust3r}, and losses on camera parameters and metric scale. We provide the full objective in \cref{sec:supp_loss}.
All training runs use 8 NVIDIA H100 GPUs.

\vspace{-10pt}
\paragraph{Backbones.}
We use three Wan models~\cite{wan2025wan}: Wan2.1-T2V-1.3B and Wan2.2-TI2V-5B, which we fully fine-tune, and Wan2.1-T2V-14B, which we adapt within our compute budget using rank-256 LoRA~\cite{hu2021lora} on all attention and feed-forward projections while training the tokens and heads in full.
We compare LoRA with full fine-tuning in \cref{sec:analysis}.
The 5B model receives $2\times$ upsampled input images (\cref{sec:method_backbone}). We also adapt V-JEPA 2.1~\cite{mur2026v} with our architecture as a non-generative video baseline.

\begin{table*}[ht]
    \centering
    \caption{\textbf{Dense multi-view reconstruction}, averaged over ETH3D, ScanNet++ v2 and TartanAirV2-WB, following MapAnything~\cite{keetha2026mapanything}. Trained on the same six datasets, our model outperforms MapAnything (Apache) on every pointmap, pose and depth metric, and on average it is on par with models trained on more data. \#Data is the number of training datasets listed by each method. VGGT-$\Omega$ additionally uses internal data and pseudo-labeled web videos. Best results: \rankkey. Per-dataset results are in \cref{sec:supp_per_dataset}. }
    \vspace{-6pt}
    \label{tab:sota}
    \footnotesize
    \setlength{\tabcolsep}{2.4pt}
    \begin{tabular}{@{}l@{\hspace{3pt}}c@{\hspace{6pt}}cccccccc@{\hspace{12pt}}cccccccc@{}}
        \toprule
        & & \multicolumn{8}{c}{2 input views} & \multicolumn{8}{c}{4 input views} \\
        \cmidrule(lr){3-10}\cmidrule(lr){11-18}
        & & \multicolumn{2}{c}{Points} & \multicolumn{2}{c}{Pose} & \multicolumn{2}{c}{Depth} & Rays & Scale & \multicolumn{2}{c}{Points} & \multicolumn{2}{c}{Pose} & \multicolumn{2}{c}{Depth} & Rays & Scale \\
        \cmidrule(lr){3-4}\cmidrule(lr){5-6}\cmidrule(lr){7-8}\cmidrule(lr){9-9}\cmidrule(lr){10-10}\cmidrule(lr){11-12}\cmidrule(lr){13-14}\cmidrule(lr){15-16}\cmidrule(lr){17-17}\cmidrule(lr){18-18}
        Method & \#Data & rel$\downarrow$ & $\tau\uparrow$ & ATE$\downarrow$ & AUC$\uparrow$ & rel$\downarrow$ & $\tau\uparrow$ & err$^\circ\downarrow$ & rel$\downarrow$ & rel$\downarrow$ & $\tau\uparrow$ & ATE$\downarrow$ & AUC$\uparrow$ & rel$\downarrow$ & $\tau\uparrow$ & err$^\circ\downarrow$ & rel$\downarrow$ \\
        \midrule
        VGGT~\cite{wang2025vggt} & 17 & 0.192 & 44.6 & 0.065 & 36.6 & 0.123 & 32.5 & 1.70 & -- & 0.220 & 44.9 & 0.122 & 34.4 & 0.119 & 32.4 & 1.57 & -- \\
        VGGT-$\Omega$~\cite{wang2026vggt-omega} & 30+ & \cellcolor{rankthree}0.119 & \cellcolor{rankthree}49.8 & \cellcolor{rankthree}0.034 & 43.1 & 0.091 & 37.5 & 1.92 & -- & \cellcolor{rankthree}0.129 & \cellcolor{rankthree}55.2 & \cellcolor{rankthree}0.061 & \cellcolor{rankthree}48.2 & \cellcolor{rankone}0.080 & \cellcolor{rankthree}44.1 & 1.46 & -- \\
        Depth Anything 3~\cite{lin2025depth} & 22 & 0.191 & 41.8 & 0.054 & 32.9 & 0.125 & 30.8 & 3.74 & -- & 0.219 & 41.6 & 0.092 & 35.6 & 0.127 & 29.7 & 3.82 & -- \\
        MapAnything (CC BY-NC)~\cite{keetha2026mapanything} & 13 & \cellcolor{ranktwo}0.114 & \cellcolor{ranktwo}54.4 & \cellcolor{ranktwo}0.028 & \cellcolor{ranktwo}50.0 & \cellcolor{ranktwo}0.079 & \cellcolor{ranktwo}47.1 & \cellcolor{rankone}1.00 & \cellcolor{rankone}0.154 & \cellcolor{ranktwo}0.124 & \cellcolor{ranktwo}56.6 & \cellcolor{ranktwo}0.060 & \cellcolor{rankone}51.6 & \cellcolor{ranktwo}0.082 & \cellcolor{rankone}47.1 & \cellcolor{rankone}0.92 & \cellcolor{rankone}0.149 \\
        MapAnything (Apache)~\cite{keetha2026mapanything} & 6 & 0.135 & 48.5 & 0.040 & \cellcolor{rankthree}44.1 & \cellcolor{rankthree}0.089 & \cellcolor{rankthree}40.0 & \cellcolor{ranktwo}1.25 & \cellcolor{ranktwo}0.180 & 0.166 & 46.8 & 0.084 & 42.1 & 0.099 & 37.6 & \cellcolor{ranktwo}1.23 & \cellcolor{ranktwo}0.170 \\
        \textbf{\ours} (ours) & 6 & \cellcolor{rankone}0.091 & \cellcolor{rankone}58.3 & \cellcolor{rankone}0.023 & \cellcolor{rankone}51.6 & \cellcolor{rankone}0.073 & \cellcolor{rankone}49.1 & \cellcolor{ranktwo}1.25 & \cellcolor{ranktwo}0.180 & \cellcolor{rankone}0.116 & \cellcolor{rankone}57.4 & \cellcolor{rankone}0.050 & \cellcolor{ranktwo}48.6 & \cellcolor{ranktwo}0.082 & \cellcolor{ranktwo}46.6 & \cellcolor{ranktwo}1.23 & \cellcolor{rankthree}0.182 \\
        \bottomrule
    \end{tabular}
    \vspace{-12pt}
\end{table*}

\begin{figure*}[t]
    \centering
    \includegraphics[width=0.99\textwidth]{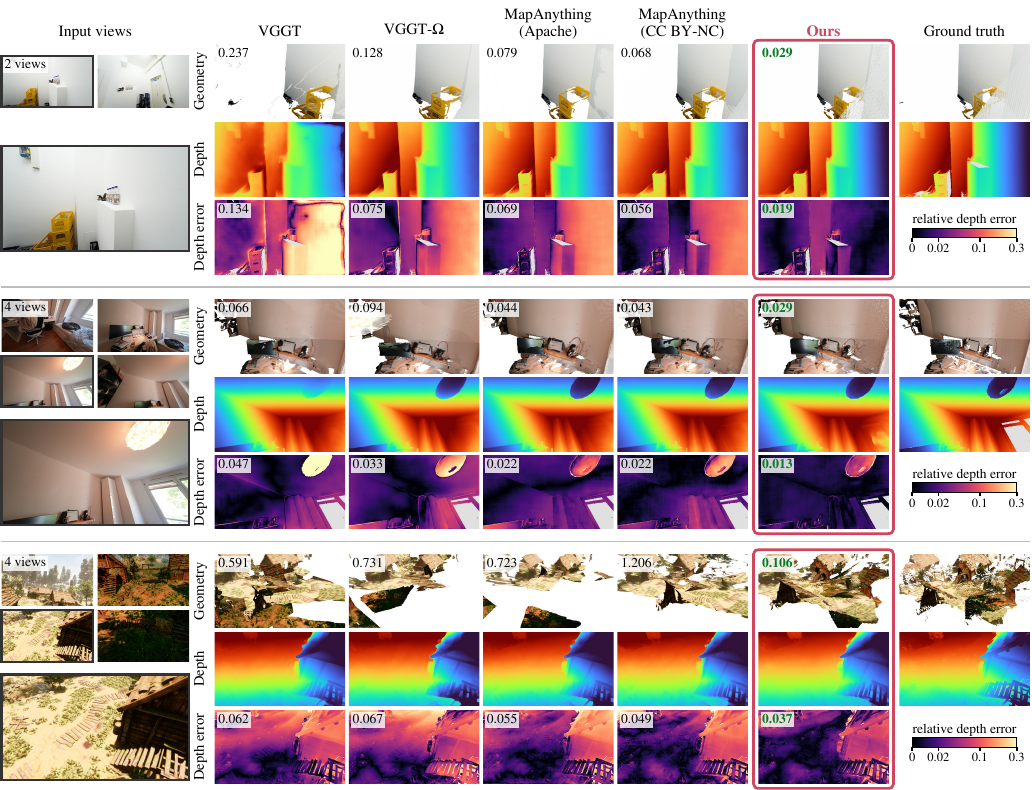}
    \vspace{-8pt}
    \caption{\textbf{Qualitative Comparisons.}
    Compared with prior methods, \ours{} better preserves scene structure and reduces depth errors across the shown indoor and outdoor examples.
    For each scene, we show fused geometry, depth for one input view, and its relative error map (darker is better).
    Numbers report scene pointmap relative error and depth relative error for the shown view.}
    \label{fig:qual}
    \vspace{-15pt}
\end{figure*}

\section{Experiments}

We ask two questions. When trained on the same data as a released MapAnything model, how does our largest model compare with state-of-the-art feed-forward methods (\cref{sec:sota})? Under identical data and supervision, how does reconstruction accuracy scale with backbone size for video generative models versus image models pretrained through self-supervision (\cref{sec:scaling})? We then analyze which design choices matter when adapting a video diffusion model to a feed-forward 3D reconstruction model (\cref{sec:analysis}).

\subsection{Experimental Setup}
\label{sec:setup}
\paragraph{Controlled backbone study.}
We study how pretrained backbone capacity translates into reconstruction accuracy, using MapAnything's established architecture for DINO and our proposed architecture for video diffusion.
All models use the same geometric objective and are trained on the same ScanNet++ v2~\cite{yeshwanth2023scannet++} training scenes. 
We follow the training setup of MapAnything: its covisibility-based pair sampler, 140K two-view sets per epoch for 50 epochs, an effective batch size of 96, and a linear-warmup cosine learning-rate schedule.
The DINO models follow MapAnything's training recipe and are initialized from DINOv2 ViT-L (0.3B), DINOv2 ViT-G (1.1B, the released MapAnything configuration), and DINOv3 ViT-7B (6.7B).
Video models follow the architecture and adaptation procedure in \cref{sec:method}.
Our models and DINOv3 use $512{\times}288$ views, yielding 576 tokens per view; DINOv2 models use $518{\times}294$ views to accommodate their 14-pixel patches.
We evaluate on 4,000 fixed two-view sets from the 38 ScanNet++ v2 validation scenes and report the final checkpoint of every run.

\vspace{-5pt}
\paragraph{Full model trained on six datasets.}
For comparison with prior work, we train the 14B model on the six datasets of the Apache-licensed MapAnything release: BlendedMVS~\cite{yao2020blendedmvs}, Mapillary Planet-Scale Depth~\cite{antequera2020mapillary}, ScanNet++ v2~\cite{yeshwanth2023scannet++}, Spring~\cite{mehl2023spring}, TartanAirV2-WB~\cite{wang2020tartanair,zhang2025ufm} and UnrealStereo4K~\cite{tosi2021smd}, with MapAnything's mixture weights.
We train the model with 2--4 views per sample.

\vspace{-5pt}
\paragraph{Benchmark and metrics.}
We use the dense multi-view benchmark of MapAnything on ETH3D~\cite{schops2017multi}, ScanNet++ v2 and TartanAirV2-WB, with test scenes held out from training and view sets sampled from the covisibility graph.
We report relative errors for metric scale, pointmaps, and depth, together with pointmap and depth inlier ratios $\tau_{1.03}$.
The inlier ratio measures the fraction of pixels whose predictions are within a factor of 1.03 of the ground truth.
For poses, we report ATE RMSE and pose-error AUC at $5^\circ$.
We evaluate intrinsics using the mean angular error of the predicted ray directions.
Pointmaps are composed from the predicted depths and cameras, so they also reflect pose and intrinsics errors.

\vspace{-5pt}
\paragraph{Baselines.}
We compare against VGGT~\cite{wang2025vggt}, VGGT-$\Omega$~\cite{wang2026vggt-omega}, Depth Anything 3~\cite{lin2025depth}, and both MapAnything models: Apache, trained on the same 6 datasets as ours, and CC BY-NC, trained on 13. All methods receive images only, at $512{\times}288$ or $518{\times}294$ depending on patch sizes.

\subsection{Comparison with State-of-the-Art Methods}
\label{sec:sota}

\cref{tab:sota} compares our 14B model with state-of-the-art feed-forward reconstruction methods under MapAnything's evaluation protocol.
Averaged over ETH3D, ScanNet++ v2, and TartanAirV2-WB, \ours{} achieves the best pointmap accuracy and lowest ATE among evaluated methods in both two- and four-view reconstruction.
Compared with MapAnything (Apache), which uses the same six training datasets, our model reduces pointmap relative error by 33\% and 30\% with two and four views and improves every pointmap, pose, and depth metric while seeing approximately $16\times$ fewer training images and $10\times$ fewer multi-view training samples.
It also surpasses VGGT-$\Omega$ and the MapAnything model trained on 13 datasets in average pointmap accuracy, demonstrating competitive reconstruction performance with substantially fewer training observations. 

The per-dataset results in \cref{sec:supp_per_dataset} show that the largest gains occur on ScanNet++ v2 and TartanAirV2-WB, whose training splits are included in our training mixture.
On these datasets, \ours{} achieves the lowest pointmap error and lowest ATE in both view settings.
On ETH3D, which is excluded from our training data, VGGT-$\Omega$ remains strongest, while \ours{} still substantially improves over the six-dataset MapAnything model.
These results establish the practical value of video generative backbones across the benchmark. The controlled study in \cref{sec:scaling} further examines how this advantage changes as pretrained capacity increases.

\cref{fig:qual} shows that \ours{} better preserves scene structure and reduces depth errors across the indoor and outdoor examples.
In the indoor scenes, our predictions more closely match the wall geometry, with lower errors across large surfaces.
In the outdoor scene, competing methods produce fragmented or misaligned geometry, whereas \ours{} recovers a more coherent reconstruction that more closely matches the ground truth.
We provide more examples in \cref{sec:supp_qual}.

\subsection{Scaling Pretrained Backbones}
\label{sec:scaling}

\paragraph{Greater returns from model capacity.}

\cref{tab:backbones} and \cref{fig:scaling_teaser}(b,c) show that the relative strengths of the two backbone families change with scale.
At around one billion parameters, DINOv2 ViT-G outperforms Wan 1.3B on most metrics, including pose AUC@5 (75.3 vs.\ 69.0) and pointmap relative error (0.050 vs.\ 0.054).
DINO improves substantially from 0.3B to 1.1B, but gains become more modest at 6.7B, where AUC@5 reaches 77.0 and pointmap error decreases to 0.047.
Video diffusion backbones show substantially larger and more sustained gains.
Wan 5B already exceeds DINOv3 7B in pose AUC@5, while Wan 14B reaches 82.5 and reduces pointmap error to 0.044.
The 14B video backbone achieves the best results on all reported pose, pointmap, and depth metrics.
Video diffusion offers both sustained gains with increasing capacity and access to larger pretrained backbones than publicly available DINO models.
Together, these advantages support video diffusion as a foundation for scaling reconstruction and motivate exploring even larger video model backbones~\cite{agarwal2026cosmos,minimax2026h3}.

\begin{table}[ht]
    \centering
    \caption{\textbf{Backbone study on ScanNet++.}
    All models are trained on ScanNet++ only, with the same loss, data and schedule, and evaluated on 4,000 two-view sets from the validation scenes. At around 1B parameters, the DINO backbones are as good as or better than video backbones; with scale, the video diffusion family improves much faster, and the 14B model is best on all pose and geometry metrics. The released MapAnything models, trained on 6 and 13 datasets, are shown in gray for reference.}
    \vspace{-5pt}
    \label{tab:backbones}
    % \footnotesize
    \setlength{\tabcolsep}{2.5pt}
    \resizebox{\columnwidth}{!}{
    \begin{tabular}{@{}llccccccc@{}}
        \toprule
        & & \multicolumn{2}{c}{Points} & \multicolumn{2}{c}{Pose} & Depth & Rays & Scale \\
        \cmidrule(lr){3-4}\cmidrule(lr){5-6}\cmidrule(lr){7-7}\cmidrule(lr){8-8}\cmidrule(lr){9-9}
        Backbone & Params & rel$\downarrow$ & $\tau\uparrow$ & AUC@5$\uparrow$ & ATE$\downarrow$ & rel$\downarrow$ & err$^\circ\downarrow$ & rel$\downarrow$ \\
        \midrule
        \multicolumn{9}{l}{\textit{Image SSL (MapAnything~\cite{keetha2026mapanything} architecture)}} \\
        DINOv2 ViT-L & 0.3B & 0.057 & 66.6 & 70.1 & 0.007 & 0.056 & 0.22 & 0.036 \\
        DINOv2 ViT-G & 1.1B & 0.050 & 71.7 & 75.3 & 0.006 & 0.050 & \textbf{0.21} & \textbf{0.031} \\
        DINOv3 ViT-7B & 6.7B & 0.047 & 73.6 & 77.0 & 0.006 & 0.048 & 0.34 & 0.033 \\
        \midrule
        \multicolumn{9}{l}{\textit{Video SSL (w/ our architecture)}} \\
        V-JEPA 2.1~\cite{mur2026v} & 1B & 0.055 & 66.6 & 67.4 & 0.008 & 0.053 & 0.28 & 0.032 \\
        \midrule
        \multicolumn{9}{l}{\textit{Video diffusion (ours)}} \\
        Wan2.1-T2V-1.3B & 1.3B & 0.054 & 69.0 & 69.0 & 0.007 & 0.054 & 0.35 & 0.036 \\
        Wan2.2-TI2V-5B & 5B & 0.049 & 72.1 & 77.5 & 0.006 & 0.050 & 0.23 & 0.034 \\
        Wan2.1-T2V-14B & 14B & \textbf{0.044} & \textbf{77.8} & \textbf{82.5} & \textbf{0.005} & \textbf{0.045} & 0.26 & 0.033 \\
        \midrule
        \multicolumn{9}{l}{\textit{Reference: released MapAnything~\cite{keetha2026mapanything} checkpoints trained on more data}} \\
        \textcolor{gray}{Apache, 6 datasets} & \textcolor{gray}{1.1B} & \textcolor{gray}{0.047} & \textcolor{gray}{73.8} & \textcolor{gray}{76.2} & \textcolor{gray}{0.006} & \textcolor{gray}{0.048} & \textcolor{gray}{0.28} & \textcolor{gray}{0.027} \\
        \textcolor{gray}{CC BY-NC, 13 datasets} & \textcolor{gray}{1.1B} & \textcolor{gray}{0.048} & \textcolor{gray}{73.4} & \textcolor{gray}{76.9} & \textcolor{gray}{0.006} & \textcolor{gray}{0.048} & \textcolor{gray}{0.32} & \textcolor{gray}{0.030} \\
        \bottomrule
    \end{tabular}
    }
    \vspace{-13pt}
\end{table}

\vspace{-8pt}
\paragraph{Video self-supervision.}
Using our reconstruction architecture, V-JEPA 2.1 (1B)~\cite{mur2026v} yields slightly higher pointmap error than Wan 1.3B, with comparable depth accuracy.
Thus, video pretraining alone does not guarantee stronger reconstruction at a given model size.
The strongest gains in our study arise from scaling the video generative family.

\begin{figure} [ht]
    \centering
    \includegraphics[width=1\linewidth]{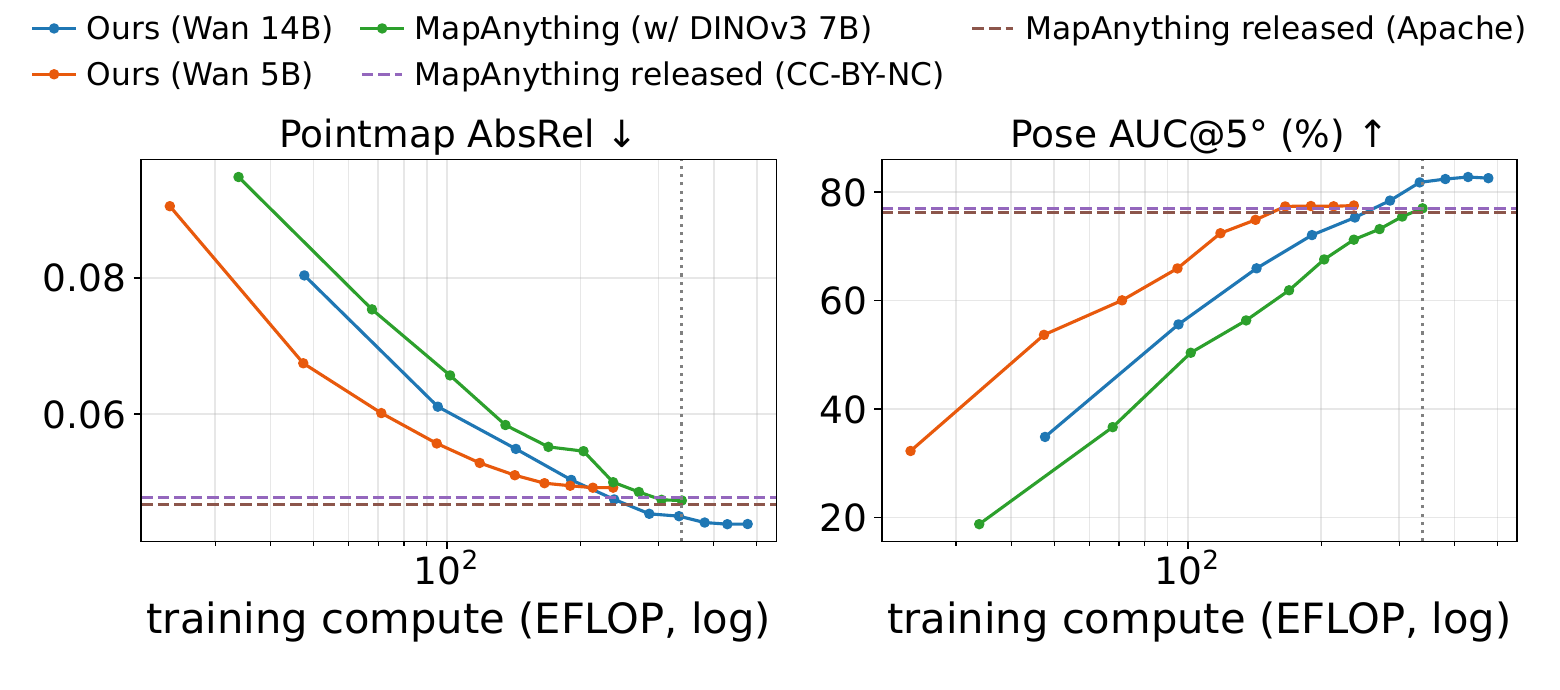}
    \vspace{-0.3in}
    \caption{\textbf{Reconstruction accuracy versus training compute.}
    Pointmap relative error (left) and pose AUC@5 (right) on ScanNet++ v2 are plotted against cumulative training FLOPs.
    Our 14B model outperforms DINO 7B at comparable compute budgets on both metrics, while Wan 5B performs strongly at smaller budgets.}
    \label{fig:compute}
    \vspace{-5pt}
\end{figure}

\vspace{-8pt}
\paragraph{Convergence and training compute.}
The advantage also appears during training.
As shown in \cref{fig:scaling_teaser}(d), Wan 14B maintains lower validation pointmap error than DINOv3 7B at every evaluated epoch and reaches the latter's final accuracy earlier.
\cref{fig:compute} examines whether the scaling advantage persists when accounting for training cost, plotting pointmap error and pose AUC@5 against cumulative training FLOPs.
Despite its larger size, Wan 14B achieves lower pointmap error and higher pose accuracy than DINOv3 7B at comparable compute budgets across the plotted range.
Wan 5B offers strong performance at smaller budgets, while additional compute allows Wan 14B to surpass two smaller models on both metrics.
These results show that scaling video generative backbones improves not only final accuracy but also the accuracy attainable within a given compute budget.
Our 14B model nevertheless has higher inference latency than the evaluated baselines, and we report the accuracy--latency trade-off in \cref{sec:supp_latency}.

% \vspace{-50pt}

\subsection{Analysis}
\label{sec:analysis}
We examine the key design choices for turning pretrained video diffusion models into accurate feed-forward reconstruction models, including architectural adaptations, fine-tuning strategies, and regression versus generation.

\subsubsection{Design choices}

\begin{table}[t]
    \centering
    \caption{\textbf{Design ablations on ScanNet++ with two input views.}
    (a) Direct geometric decoding improves depth and pointmap accuracy over VAE decoding.
    (b) Increasing spatial token resolution substantially improves Wan 5B, with input upsampling performing best.
    (c) Camera tokens and pretrained global attention provide modest pose gains, while LoRA matches the depth and pointmap errors of full fine-tuning, with slightly lower pose accuracy.}
    \vspace{-5pt}
    \label{tab:ablation}
    \footnotesize
    \setlength{\tabcolsep}{2.5pt}
    \resizebox{\columnwidth}{!}{
    \begin{tabular}{@{}lcccccccc@{}}
        \toprule
        & \multicolumn{2}{c}{Points} & \multicolumn{2}{c}{Pose} & \multicolumn{2}{c}{Depth} & Rays & Scale \\
        \cmidrule(lr){2-3}\cmidrule(lr){4-5}\cmidrule(lr){6-7}\cmidrule(lr){8-8}\cmidrule(lr){9-9}
        Variant & rel$\downarrow$ & $\tau\uparrow$ & ATE$\downarrow$ & AUC$\uparrow$ & rel$\downarrow$ & $\tau\uparrow$ & err$^\circ\downarrow$ & rel$\downarrow$ \\
        \midrule
        \multicolumn{9}{l}{\textit{(a) Depth decoding, Wan 1.3B}} \\
        VAE depth decoding & 0.060 & 60.8 & \textbf{0.007} & \textbf{69.4} & 0.062 & 52.4 & 0.38 & 0.038 \\
        \textbf{Ours} (direct geometric decoding) & \textbf{0.054} & \textbf{69.0} & \textbf{0.007} & 69.0 & \textbf{0.054} & \textbf{62.1} & \textbf{0.35} & \textbf{0.036} \\
        \midrule
        \multicolumn{9}{l}{\textit{(b) Tokens per view, Wan 5B}} \\
        144 tokens ($2{\times}2$ patch) & 0.060 & 63.5 & 0.008 & 68.3 & 0.060 & 56.3 & 0.35 & 0.040 \\
        576 tokens ($1{\times}1$ patch) & 0.051 & 70.6 & \textbf{0.006} & 76.3 & 0.052 & 63.5 & 0.33 & \textbf{0.034} \\
        \textbf{Ours}, 576 tokens (upsampled) & \textbf{0.049} & \textbf{72.1} & \textbf{0.006} & \textbf{77.5} & \textbf{0.050} & \textbf{66.2} & \textbf{0.23} & \textbf{0.034} \\
        \midrule
        \multicolumn{9}{l}{\textit{(c) Other architecture choices, Wan 1.3B}} \\
        Pooled pose head~\cite{keetha2026mapanything} & \textbf{0.054} & 68.6 & \textbf{0.007} & 67.9 & \textbf{0.054} & 61.3 & 0.38 & \textbf{0.036} \\
        Alternating attention & 0.055 & 68.1 & \textbf{0.007} & 67.0 & 0.055 & 61.0 & 0.36 & 0.038 \\
        LoRA ($r{=}256$) & \textbf{0.054} & 67.9 & \textbf{0.007} & 67.1 & \textbf{0.054} & 60.8 & 0.37 & 0.039 \\
        \textbf{Ours} (full fine-tune) & \textbf{0.054} & \textbf{69.0} & \textbf{0.007} & \textbf{69.0} & \textbf{0.054} & \textbf{62.1} & \textbf{0.35} & \textbf{0.036} \\
        \bottomrule
        \vspace{-20pt}
    \end{tabular}
    }
\end{table}

\paragraph{Direct geometric decoding vs.\ VAE decoding.}
GenCeption~\cite{wang2026video} uses the video VAE for depth decoding: it represents depth as a color image and regresses its latent encoding in a single forward pass.
We evaluate this alternative on our 1.3B model by replacing the DPT-style depth head with VAE decoding and supervising the predicted latent with an L2 loss.
Pose accuracy remains similar, but pointmap inlier ratio drops from 69.0\% to 60.8\% and depth inlier ratio from 62.1\% to 52.4\%, resulting in the \emph{largest} geometry errors among the architectural ablations (\cref{tab:ablation}).
This degradation may reflect both the limited precision of representing depth through an appearance VAE and the loss of direct geometric supervision.
Our dense head produces explicit depth during training, enabling valid-pixel masking and pointmap losses that jointly constrain depth, cameras, and metric scale.
These results support direct geometric decoding for accurate joint reconstruction.

\vspace{-8pt}
\paragraph{Tokens matter as much as parameters.}
Wan2.2-TI2V-5B uses a VAE with $16\times$ spatial downsampling, compared with $8\times$ for Wan 1.3B and 14B.
Together with the pretrained patch embedding, this compresses each $512{\times}288$ view into 144 tokens, four times fewer than the other video backbones.
With this reduced token budget, the 5B model has higher pointmap error than the 1.3B model despite its larger capacity (\cref{tab:ablation}, middle).

We compare two ways to restore 576 tokens per view without adding parameters.
Folding the patch embedding to $1{\times}1$ improves pose AUC@5 from 68.3 to 76.3, but changes how the pretrained transformer receives latent features.
Instead, upsampling the images $2\times$ before VAE encoding offsets the additional spatial compression, reducing the effective downsampling factor from 16 to 8 relative to the original image.
This preserves the pretrained patch embedding and further improves AUC@5 to 77.5, with better depth and ray accuracy.
We adopt this approach for our 5B model.

These results show that increased model capacity alone is insufficient: preserving spatial token resolution is crucial for translating that capacity into geometric accuracy.
For larger video generators with more aggressive VAE compression, scaling model capacity may need to be accompanied by restoring spatial token resolution.
Input upsampling provides a simple way to do so while preserving the pretrained architecture.

\vspace{-10pt}
\paragraph{Other design choices.}
We examine camera prediction, attention layout, and fine-tuning strategy on Wan 1.3B (\cref{tab:ablation}).
Replacing our learnable camera query tokens with MapAnything's head based on pooled image features leaves depth and pointmap errors unchanged, but lowers pose AUC@5 from 69.0 to 67.9.
Adopting an alternating frame-wise and global attention layout, with temporal RoPE disabled, yields slightly lower accuracy.
The modest gap in our two-view experiments suggests that video generative priors also transfer effectively to alternating attention~\cite{wang2025vggt}, which could reduce compute and memory costs with more input views.
Finally, rank-256 LoRA matches full fine-tuning in depth and pointmap errors, with a lower pose AUC@5 of 67.1.
This supports LoRA as a practical adaptation strategy for our 14B model within the available compute budget.
Our observed scaling gains may therefore be conservative, as full fine-tuning of the 14B model could yield further improvements with additional compute.

% \paragraph{Regression or generation?}
\subsubsection{Regression or generation?}

Our model regresses depth, cameras, and scale in a single pass.
We compare it with a generative variant using the same Wan 1.3B backbone and output heads, trained by flow matching with $x$-prediction~\cite{li2026back}.
It uses the same geometric loss and predicts geometry from noise in $K$ sampling steps.
With one step, it performs slightly worse than direct regression (\cref{tab:generative}).
Increasing the number of steps further degrades pointmap, pose, and depth accuracy.

\begin{table}[t]
    \centering
    \caption{\textbf{Regression versus generation on ScanNet++.}
    Using the same Wan 1.3B backbone and output heads with two input views, direct regression achieves better accuracy than flow-matching prediction. Additional sampling steps further degrade accuracy.}
    \vspace{-5pt}
    \label{tab:generative}
    \footnotesize
    \setlength{\tabcolsep}{2.5pt}
    \resizebox{\columnwidth}{!}{
    \begin{tabular}{@{}lcccccccc@{}}
        \toprule
        & \multicolumn{2}{c}{Points} & \multicolumn{2}{c}{Pose} & \multicolumn{2}{c}{Depth} & Rays & Scale \\
        \cmidrule(lr){2-3}\cmidrule(lr){4-5}\cmidrule(lr){6-7}\cmidrule(lr){8-8}\cmidrule(lr){9-9}
        Variant & rel$\downarrow$ & $\tau\uparrow$ & ATE$\downarrow$ & AUC$\uparrow$ & rel$\downarrow$ & $\tau\uparrow$ & err$^\circ\downarrow$ & rel$\downarrow$ \\
        \midrule
        Generative, 1 step & 0.058 & 65.6 & \textbf{0.007} & 68.8 & 0.058 & 58.1 & 0.37 & 0.038 \\
        Generative, 4 steps & 0.059 & 64.3 & 0.009 & 68.0 & 0.060 & 56.9 & 0.36 & 0.038 \\
        Generative, 10 steps & 0.061 & 63.3 & 0.009 & 66.5 & 0.061 & 55.9 & 0.37 & 0.038 \\
        \textbf{Ours} (regression) & \textbf{0.054} & \textbf{69.0} & \textbf{0.007} & \textbf{69.0} & \textbf{0.054} & \textbf{62.1} & \textbf{0.35} & \textbf{0.036} \\
        \bottomrule
    \end{tabular}
    \vspace{-30pt}
    }
\end{table}

\begin{figure}[t]
    \centering
    \includegraphics[width=\linewidth]{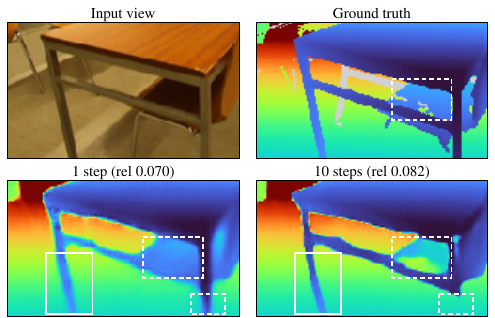}
    \vspace{-0.2in}
    \caption{\textbf{More sampling steps yield sharper but less accurate depth.} Increasing the number of sampling steps from 1 to 10 sharpens the left table leg (solid box) and the crossbar, but introduces new errors (dashed boxes): the lower part of the right leg disappears, and the chair seat shifts toward the background. 
    Relative errors are measured over the full view.} 
    \label{fig:flow_steps}
    \vspace{-10pt}
\end{figure}

Additional sampling steps produce sharper depths, but the added detail is not necessarily geometrically accurate (\cref{fig:flow_steps}).
In the illustrated example, additional sampling steps sharpen some boundaries while introducing new geometric errors.
These results support direct geometric regression as an effective way to use video generative priors for reconstruction.

\section{Looking Ahead: What to Scale?}
\label{sec:outlook}

\begin{figure*}[t]
    \centering
    \includegraphics[width=\textwidth]{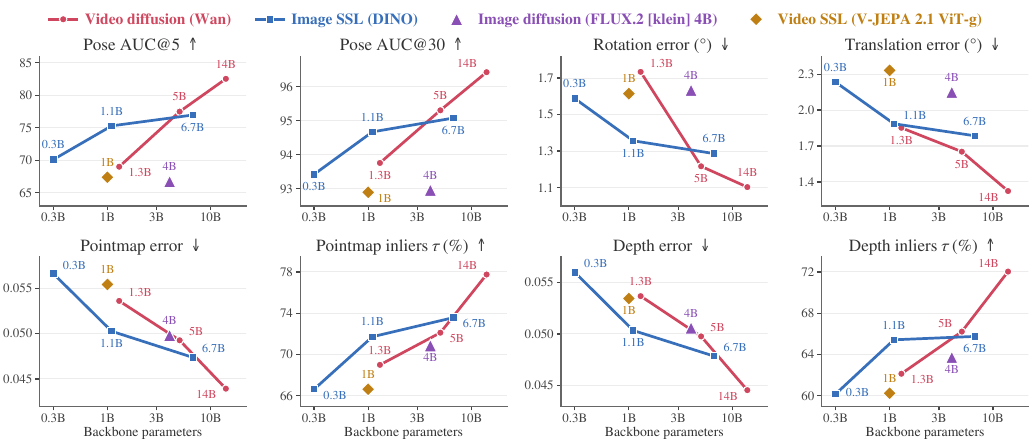}
    \vspace{-0.22in}
    \caption{\textbf{Pretraining transfers differently to depth and pose.}
    We extend the backbone study with FLUX.2 [klein] Base 4B, reporting pose metrics (top) and pointmap and depth metrics (bottom).
    The image generator nearly matches Wan 5B in depth and pointmap error but remains substantially weaker in pose estimation.
    All models use the same ScanNet++ v2 training data, loss, and schedule and are evaluated on 4,000 fixed two-view sets.}
    \label{fig:outlook_scaling}
    \vspace{-8pt}
\end{figure*}

\ours{} shows that reconstruction accuracy can grow with the capacity of a pretrained video generator, but it is a first step rather than a finished tool: our 14B model has higher latency than current feed-forward models, is trained on only 6 datasets, and is evaluated with up to 4 views.
We close with four observations from our controlled backbone study on what the next round of scaling should build on.

\begin{figure}[t]
    \centering
    \includegraphics[width=\linewidth]{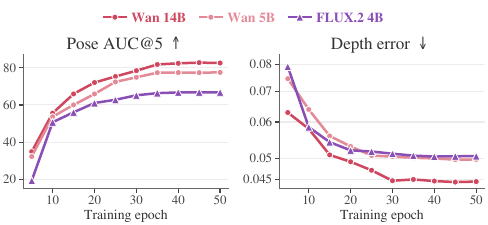}
    \vspace{-0.25in}
    \caption{\textbf{Image vs.\ video generators over training.}
    Pose AUC@5 and depth error on ScanNet++ v2.
    FLUX.2 4B reaches a low depth error early, close to Wan 14B at epoch 10, but its pose accuracy levels off 10.7 AUC@5 points below that of Wan 5B.}
    \label{fig:outlook_convergence}
    \vspace{-10pt}
\end{figure}

\vspace{-8pt}
\paragraph{What does \emph{video} diffusion add?}
We extend our backbone study with FLUX.2 [klein] Base 4B~\cite{flux-2-2025} to examine how image-generative priors transfer to 3D reconstruction.
Pretrained for both text-to-image generation and multi-reference editing, its transformer already learns to process multiple images jointly.
We fully fine-tune it with the same data, loss, schedule, output heads, and token budget as the video models, retaining its reference-image positional encoding.

In \cref{fig:outlook_scaling}, FLUX.2 tracks the video-backbone trend in depth and pointmap error for its size, but falls well below the pose trend.
The training curves reveal strong early transfer to depth estimation (\cref{fig:outlook_convergence}): FLUX.2 achieves lower depth error than Wan 5B and reaches accuracy comparable to Wan 14B in the early epochs.
Its depth error then plateaus, while Wan 14B continues to improve.
For pose, both video backbones remain better throughout training, and the gap persists after the curves level off.

The strong depth transfer is consistent with Modality Forcing~\cite{duisterhof2026modality}, which shows that scaling image generative pretraining improves depth prediction.
Our results suggest an additional benefit from learning to generate coherent observations across viewpoints through video generative pretraining.
Although multi-reference editing encourages relating content across images, it need not preserve a common scene under camera motion.
Generating coherent video encourages precisely this consistency.
This points to the promise of scaling video generative priors for both scene structure and the camera relationships needed for 3D reconstruction.

\vspace{-8pt}
\paragraph{Scaling pretrained capacity.}
Scaling reconstruction involves both the size of the network and the capacity of its pretrained foundation.
VGGT-$\Omega$~\cite{wang2026vggt-omega} demonstrates gains from enlarging a DINO-based reconstruction network to 10B parameters, while MapAnything~\cite{keetha2026mapanything} and Depth Anything 3~\cite{lin2025depth} highlight the value of pretrained initialization for multi-view processing.
However, adding or duplicating transformer blocks does not itself provide the priors of a larger model pretrained as a whole.
This makes the availability of larger pretrained backbones consequential.
The released DINO family reaches 7B parameters~\cite{simeoni2025dinov3}, whereas video generators offer larger pretrained transformers, including Wan2.1~\cite{wan2025wan} at 14B and MiniMax-H3~\cite{minimax2026h3} at 33B.
Our results show that the capacity of a 14B video transformer transfers effectively to reconstruction under fixed downstream data and supervision.
A preliminary experiment with MiniMax-H3 extends this observation beyond 14B, further improving pointmap accuracy over Wan 14B.
These results motivate exploring even larger video generators, allowing reconstruction to benefit from continued generative pretraining without requiring a corresponding increase in 3D-annotated data.

\vspace{-8pt}
\paragraph{Newer generators compress more.}
Continued scaling in video generation brings increasingly compressed representations.
Wan2.2-TI2V-5B and MiniMax-H3 use $16\times$ spatial downsampling, compared with $8\times$ for Wan2.1, while LTX-Video reaches $32\times$~\cite{HaCohen2024LTXVideo}.
Stronger compression makes generation more affordable by reducing the sequence length processed by the transformer, but this efficiency can come at the expense of spatial precision when adapting the backbone for 3D reconstruction.
Our token-resolution ablation (\cref{tab:ablation}b) shows that larger model capacity alone does not compensate for a coarser spatial representation.
Although direct geometric decoding bypasses the output VAE, the input encoder still determines what spatial information reaches the transformer.

Input upsampling offers a simple way to preserve spatial token resolution without changing the pretrained architecture.
However, it partly reverses the computational savings that motivate stronger compression.
Maintaining an effective downsampling factor of 8 requires four times as many input pixels for a $16\times$ VAE and sixteen times as many for a $32\times$ VAE.
As generators become more compressed, simply increasing the upsampling factor may therefore become an expensive way to expose their capacity to geometric prediction.
This raises a broader question for future work: how much spatial detail can be preserved without sacrificing the efficiency of compact latents?
Adapting the encoder with geometric supervision, or combining compact pretrained latents with a lightweight path for higher-resolution image features, could offer alternatives.
Scaling reconstruction will thus require considering how compute is allocated between backbone capacity and spatial resolution, rather than increasing either in isolation.

\paragraph{Video first, then 3D.}
A broader question is where large-scale video learning enters the reconstruction pipeline.
VGGT-$\Omega$~\cite{wang2026vggt-omega} first learns reconstruction with geometric supervision, then extends this knowledge to unlabeled videos through teacher--student self-distillation.
Our approach places video learning before geometric supervision: the backbone learns relationships across observations through large-scale video generation, and reconstruction training adapts these priors into explicit geometry and cameras.
This follows the successful pattern of generative language-model pretraining followed by supervised adaptation~\cite{radford2018improving}.
It offers a natural division of labor: abundant video provides a scalable learning signal for acquiring spatial priors, while 3D annotations teach the model to express them as precise geometric predictions.
Our results motivate investing in this pretrained foundation, with reconstruction benefiting from improvements in video generation under a fixed downstream supervision budget.
Together with our controlled scaling study, they encourage exploring larger video backbones and more diverse reconstruction data, while treating geometric supervision as an adaptation stage rather than the sole driver of spatial learning.

\section{Conclusion}
\label{sec:conclusion}

We presented \ours{}, which uses pretrained video diffusion transformers to predict geometry, cameras, and metric scale from sparse, unposed images in a single forward pass.
Our analysis highlights direct geometric decoding, spatial token resolution, and single-pass regression as key to accurate reconstruction.
Under the same training data, geometric supervision, and schedule, video generative backbones show greater returns from increasing capacity than DINO-initialized MapAnything.
After training on six datasets, our 14B model achieves the best average pointmap accuracy among evaluated methods on MapAnything's published benchmark, while seeing substantially fewer training images than its same-data baseline.

A practical advantage of video diffusion is access to large pretrained backbones whose capacity can be transferred to reconstruction.
Our experiments demonstrate continued gains up to 14B parameters under the same reconstruction training data and supervision.
Continued progress in video generation therefore offers a promising source of stronger reconstruction backbones without a corresponding increase in 3D-annotated training data.

\vspace{8pt}
{\small
    \noindent \textbf{Acknowledgments:}
    We thank Prof.\ Shubham Tulsiani for his insightful discussions and perspectives. We also thank Nikhil
    Keetha, Yuchen Zhang, and other members of Deva's lab at CMU for their valuable feedback and suggestions.

    This work used Bridges-2 at Pittsburgh Supercomputing Center through allocation \texttt{cis250177p} from the
    Advanced Cyberinfrastructure Coordination Ecosystem: Services \& Support (ACCESS) program, which is
    supported by National Science Foundation grants \#2138259, \#2138286, \#2138307, \#2137603, and \#2138296.
    This work was supported by Intelligence Advanced Research Projects Activity (IARPA) via Department of
    Interior/Interior Business Center (DOI/IBC) contract number 140D0423C0074. The U.S. Government is authorized
    to reproduce and distribute reprints for Governmental purposes notwithstanding any copyright annotation
    thereon. Disclaimer: The views and conclusions contained herein are those of the authors and should not be
    interpreted as necessarily representing the official policies or endorsements, either expressed or implied,
    of IARPA, DOI/IBC, or the U.S. Government.\par}

{
    \small
    \bibliographystyle{ieeenat_fullname}
    \bibliography{main}
}

\appendix
\newpage
\begin{center}
{\Large \textbf{Appendix}}
\end{center}
% \tableofcontents

%------------------------------------------------------------------------
\section{Per-Dataset Results}
\label{sec:supp_per_dataset}

\cref{tab:supp_per_dataset} reports results on the test sets of ScanNet++ v2, TartanAirV2-WB, and ETH3D with two and four input views, complementing the averages reported in the main paper.

On ScanNet++ v2 and TartanAirV2-WB, whose training splits are included in our training mixture, \ours{} consistently improves pointmap accuracy over MapAnything trained on the same six datasets.
In both view settings, our model achieves the lowest pointmap relative error and lowest ATE among all evaluated methods, including those trained on substantially more datasets.
The gains are particularly large on TartanAirV2-WB, where pointmap error decreases by approximately 40\% and 32\% relative to the six-dataset MapAnything model for two and four views, respectively.
On ScanNet++ v2, \ours{} also achieves the lowest depth error and highest depth inlier ratio.

On ETH3D, which is not in our training data, VGGT-$\Omega$ remains strongest.
Nevertheless, \ours{} substantially improves every reported pointmap, pose, and depth metric over the six-dataset MapAnything model, reducing pointmap relative error by approximately 23\% and 33\% with two and four views, respectively.
Our pointmap error is also comparable to VGGT in both settings, despite using six training datasets compared with VGGT's seventeen.

These results highlight a broader route to scaling reconstruction: learning transferable spatial priors through large-scale video generation, then adapting them with geometric supervision.
In this setting, 3D annotations help refine pretrained knowledge into explicit scene predictions, allowing reconstruction to benefit from continued progress in video generation without a corresponding increase in 3D-annotated data.
Together with our controlled scaling study, these findings motivate exploring larger pretrained video generative backbones and more diverse reconstruction training data.

\begin{table*}[t]
    \centering
    \caption{\textbf{Per-dataset dense multi-view reconstruction} with two (left) and four (right) input views.
    \ours{} achieves the lowest pointmap error on ScanNet++ v2 and TartanAirV2-WB and substantially improves over MapAnything (Apache) on ETH3D, where VGGT-$\Omega$ remains strongest.
    All methods receive images only. Best results per dataset: \rankkey.}
    \label{tab:supp_per_dataset}
    \scriptsize
    \setlength{\tabcolsep}{2pt}
    \resizebox{0.495\textwidth}{!}{
    \begin{tabular}{@{}l@{\hspace{3pt}}c@{\hspace{5pt}}cccccccc@{}}
        \toprule
        & & \multicolumn{2}{c}{Points} & \multicolumn{2}{c}{Pose} & \multicolumn{2}{c}{Depth} & Rays & Scale \\
        \cmidrule(lr){3-4}\cmidrule(lr){5-6}\cmidrule(lr){7-8}\cmidrule(lr){9-9}\cmidrule(lr){10-10}
        Method & \#Data & rel$\downarrow$ & $\tau\uparrow$ & ATE$\downarrow$ & AUC$\uparrow$ & rel$\downarrow$ & $\tau\uparrow$ & err$^\circ\downarrow$ & rel$\downarrow$ \\
        \midrule
        \multicolumn{10}{l}{\textit{ScanNet++ v2}} \\
        VGGT~\cite{wang2025vggt} & 17 & 0.100 & 50.6 & 0.025 & 35.3 & 0.095 & 27.9 & 2.23 & -- \\
        VGGT-$\Omega$~\cite{wang2026vggt-omega} & 30+ & 0.114 & 38.5 & 0.036 & 24.2 & 0.114 & 16.3 & 3.53 & -- \\
        Depth Anything 3~\cite{lin2025depth} & 22 & 0.166 & 29.4 & 0.047 & 18.0 & 0.142 & 15.4 & 5.80 & -- \\
        MapAnything (CC BY-NC)~\cite{keetha2026mapanything} & 13 & \cellcolor{ranktwo}0.047 & \cellcolor{ranktwo}73.2 & \cellcolor{rankone}0.006 & \cellcolor{rankthree}76.5 & \cellcolor{ranktwo}0.048 & \cellcolor{ranktwo}66.6 & \cellcolor{rankthree}0.31 & \cellcolor{rankone}0.034 \\
        MapAnything (Apache)~\cite{keetha2026mapanything} & 6 & \cellcolor{rankthree}0.049 & \cellcolor{rankthree}71.7 & \cellcolor{rankone}0.006 & \cellcolor{ranktwo}77.3 & \cellcolor{rankthree}0.051 & \cellcolor{rankthree}65.1 & \cellcolor{rankone}0.27 & \cellcolor{rankthree}0.040 \\
        \textbf{\ours} (ours) & 6 & \cellcolor{rankone}0.043 & \cellcolor{rankone}78.2 & \cellcolor{rankone}0.006 & \cellcolor{rankone}79.9 & \cellcolor{rankone}0.043 & \cellcolor{rankone}72.5 & \cellcolor{ranktwo}0.29 & \cellcolor{ranktwo}0.038 \\
        \midrule
        \multicolumn{10}{l}{\textit{TartanAirV2-WB}} \\
        VGGT~\cite{wang2025vggt} & 17 & 0.404 & 19.8 & 0.148 & 13.2 & 0.224 & 14.7 & 2.08 & -- \\
        VGGT-$\Omega$~\cite{wang2026vggt-omega} & 30+ & \cellcolor{ranktwo}0.203 & \cellcolor{rankone}37.6 & \cellcolor{ranktwo}0.058 & \cellcolor{ranktwo}27.6 & \cellcolor{ranktwo}0.128 & \cellcolor{ranktwo}27.5 & 1.57 & -- \\
        Depth Anything 3~\cite{lin2025depth} & 22 & 0.339 & 26.6 & 0.096 & 16.0 & 0.185 & 19.1 & 3.77 & -- \\
        MapAnything (CC BY-NC)~\cite{keetha2026mapanything} & 13 & \cellcolor{rankthree}0.238 & 28.4 & \cellcolor{rankthree}0.067 & 18.8 & \cellcolor{rankthree}0.143 & \cellcolor{rankthree}20.8 & \cellcolor{rankthree}1.41 & \cellcolor{ranktwo}0.282 \\
        MapAnything (Apache)~\cite{keetha2026mapanything} & 6 & 0.260 & \cellcolor{rankthree}28.5 & 0.082 & \cellcolor{rankthree}20.0 & 0.153 & 19.1 & \cellcolor{ranktwo}1.30 & \cellcolor{rankone}0.281 \\
        \textbf{\ours} (ours) & 6 & \cellcolor{rankone}0.155 & \cellcolor{ranktwo}37.4 & \cellcolor{rankone}0.044 & \cellcolor{rankone}30.0 & \cellcolor{rankone}0.120 & \cellcolor{rankone}29.6 & \cellcolor{rankone}1.18 & \cellcolor{rankthree}0.320 \\
        \midrule
        \multicolumn{10}{l}{\textit{ETH3D}} \\
        VGGT~\cite{wang2025vggt} & 17 & 0.072 & \cellcolor{rankthree}63.5 & 0.023 & \cellcolor{rankthree}61.2 & 0.051 & \cellcolor{rankthree}55.0 & \cellcolor{ranktwo}0.80 & -- \\
        VGGT-$\Omega$~\cite{wang2026vggt-omega} & 30+ & \cellcolor{rankone}0.039 & \cellcolor{rankone}73.3 & \cellcolor{rankone}0.008 & \cellcolor{rankone}77.4 & \cellcolor{rankone}0.032 & \cellcolor{rankone}68.6 & \cellcolor{rankone}0.66 & -- \\
        Depth Anything 3~\cite{lin2025depth} & 22 & \cellcolor{rankthree}0.069 & \cellcolor{ranktwo}69.4 & \cellcolor{rankthree}0.019 & \cellcolor{ranktwo}64.8 & \cellcolor{ranktwo}0.046 & \cellcolor{ranktwo}57.9 & 1.64 & -- \\
        MapAnything (CC BY-NC)~\cite{keetha2026mapanything} & 13 & \cellcolor{ranktwo}0.056 & 61.6 & \cellcolor{ranktwo}0.012 & 54.6 & \cellcolor{ranktwo}0.046 & 53.9 & \cellcolor{rankthree}1.29 & \cellcolor{rankone}0.146 \\
        MapAnything (Apache)~\cite{keetha2026mapanything} & 6 & 0.096 & 45.2 & 0.033 & 34.9 & 0.065 & 36.0 & 2.16 & \cellcolor{rankthree}0.218 \\
        \textbf{\ours} (ours) & 6 & 0.074 & 59.3 & \cellcolor{rankthree}0.019 & 44.9 & 0.055 & 45.3 & 2.29 & \cellcolor{ranktwo}0.183 \\
        \bottomrule
    \end{tabular}
    }
    \hfill
    \resizebox{0.495\textwidth}{!}{
    \begin{tabular}{@{}l@{\hspace{3pt}}c@{\hspace{5pt}}cccccccc@{}}
        \toprule
        & & \multicolumn{2}{c}{Points} & \multicolumn{2}{c}{Pose} & \multicolumn{2}{c}{Depth} & Rays & Scale \\
        \cmidrule(lr){3-4}\cmidrule(lr){5-6}\cmidrule(lr){7-8}\cmidrule(lr){9-9}\cmidrule(lr){10-10}
        Method & \#Data & rel$\downarrow$ & $\tau\uparrow$ & ATE$\downarrow$ & AUC$\uparrow$ & rel$\downarrow$ & $\tau\uparrow$ & err$^\circ\downarrow$ & rel$\downarrow$ \\
        \midrule
        \multicolumn{10}{l}{\textit{ScanNet++ v2}} \\
        VGGT~\cite{wang2025vggt} & 17 & 0.091 & 55.6 & 0.039 & 31.8 & 0.088 & 31.6 & 1.77 & -- \\
        VGGT-$\Omega$~\cite{wang2026vggt-omega} & 30+ & 0.085 & 51.0 & 0.035 & 38.9 & 0.082 & 30.6 & 1.93 & -- \\
        Depth Anything 3~\cite{lin2025depth} & 22 & 0.146 & 31.8 & 0.049 & 20.3 & 0.124 & 16.3 & 5.45 & -- \\
        MapAnything (CC BY-NC)~\cite{keetha2026mapanything} & 13 & \cellcolor{ranktwo}0.044 & \cellcolor{ranktwo}78.0 & \cellcolor{ranktwo}0.013 & \cellcolor{rankone}77.8 & \cellcolor{ranktwo}0.047 & \cellcolor{ranktwo}69.0 & \cellcolor{rankthree}0.32 & \cellcolor{rankone}0.031 \\
        MapAnything (Apache)~\cite{keetha2026mapanything} & 6 & \cellcolor{rankthree}0.045 & \cellcolor{rankthree}76.4 & \cellcolor{ranktwo}0.013 & \cellcolor{ranktwo}76.6 & \cellcolor{rankthree}0.049 & \cellcolor{rankthree}67.2 & \cellcolor{rankone}0.27 & \cellcolor{rankthree}0.037 \\
        \textbf{\ours} (ours) & 6 & \cellcolor{rankone}0.040 & \cellcolor{rankone}81.1 & \cellcolor{rankone}0.011 & \cellcolor{rankthree}76.1 & \cellcolor{rankone}0.044 & \cellcolor{rankone}73.3 & \cellcolor{ranktwo}0.30 & \cellcolor{ranktwo}0.033 \\
        \midrule
        \multicolumn{10}{l}{\textit{TartanAirV2-WB}} \\
        VGGT~\cite{wang2025vggt} & 17 & 0.479 & 18.4 & 0.283 & 13.5 & 0.216 & 13.8 & 2.13 & -- \\
        VGGT-$\Omega$~\cite{wang2026vggt-omega} & 30+ & \cellcolor{ranktwo}0.266 & \cellcolor{rankone}37.6 & \cellcolor{ranktwo}0.136 & \cellcolor{ranktwo}28.3 & \cellcolor{rankone}0.131 & \cellcolor{rankone}27.1 & 1.94 & -- \\
        Depth Anything 3~\cite{lin2025depth} & 22 & 0.452 & 23.0 & 0.211 & 16.4 & 0.215 & 12.9 & 4.60 & -- \\
        MapAnything (CC BY-NC)~\cite{keetha2026mapanything} & 13 & \cellcolor{rankthree}0.270 & \cellcolor{rankthree}30.5 & \cellcolor{rankthree}0.140 & \cellcolor{rankthree}24.3 & \cellcolor{rankthree}0.153 & \cellcolor{rankthree}20.4 & \cellcolor{rankthree}1.31 & \cellcolor{ranktwo}0.286 \\
        MapAnything (Apache)~\cite{keetha2026mapanything} & 6 & 0.324 & 24.4 & 0.179 & 17.7 & 0.165 & 16.9 & \cellcolor{ranktwo}1.26 & \cellcolor{rankone}0.259 \\
        \textbf{\ours} (ours) & 6 & \cellcolor{rankone}0.221 & \cellcolor{ranktwo}36.8 & \cellcolor{rankone}0.103 & \cellcolor{rankone}28.5 & \cellcolor{ranktwo}0.140 & \cellcolor{ranktwo}26.2 & \cellcolor{rankone}1.16 & \cellcolor{rankthree}0.335 \\
        \midrule
        \multicolumn{10}{l}{\textit{ETH3D}} \\
        VGGT~\cite{wang2025vggt} & 17 & 0.091 & 60.6 & 0.043 & \cellcolor{rankthree}58.0 & 0.051 & 51.8 & \cellcolor{ranktwo}0.82 & -- \\
        VGGT-$\Omega$~\cite{wang2026vggt-omega} & 30+ & \cellcolor{rankone}0.037 & \cellcolor{rankone}77.1 & \cellcolor{rankone}0.012 & \cellcolor{rankone}77.4 & \cellcolor{rankone}0.027 & \cellcolor{rankone}74.7 & \cellcolor{rankone}0.50 & -- \\
        Depth Anything 3~\cite{lin2025depth} & 22 & \cellcolor{ranktwo}0.059 & \cellcolor{ranktwo}70.1 & \cellcolor{ranktwo}0.017 & \cellcolor{ranktwo}69.9 & \cellcolor{ranktwo}0.041 & \cellcolor{ranktwo}59.9 & 1.40 & -- \\
        MapAnything (CC BY-NC)~\cite{keetha2026mapanything} & 13 & \cellcolor{rankthree}0.060 & \cellcolor{rankthree}61.3 & \cellcolor{rankthree}0.025 & 52.7 & \cellcolor{rankthree}0.045 & \cellcolor{rankthree}52.1 & \cellcolor{rankthree}1.13 & \cellcolor{rankone}0.131 \\
        MapAnything (Apache)~\cite{keetha2026mapanything} & 6 & 0.128 & 39.8 & 0.060 & 32.0 & 0.083 & 28.8 & 2.15 & \cellcolor{rankthree}0.214 \\
        \textbf{\ours} (ours) & 6 & 0.086 & 54.3 & 0.037 & 41.3 & 0.064 & 40.4 & 2.22 & \cellcolor{ranktwo}0.177 \\
        \bottomrule
    \end{tabular}
    }
\end{table*}

%------------------------------------------------------------------------
\section{Additional Qualitative Results}
\label{sec:supp_qual}

\begin{figure*}[t]
    \centering
    \includegraphics[width=\textwidth]{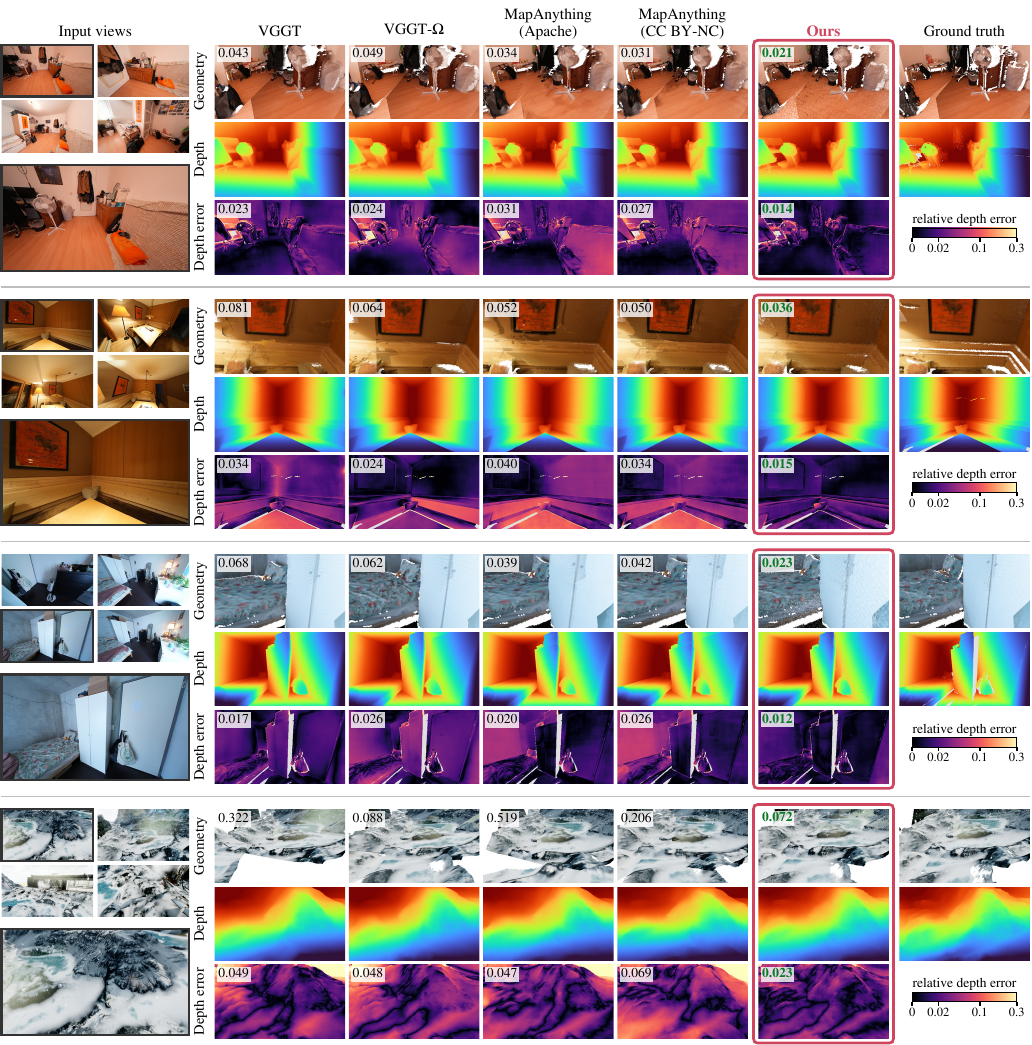}
    \caption{\textbf{More qualitative comparisons.} For each scene, we show fused geometry, depth for one input view, and its relative error map (darker is better).
    Numbers report scene pointmap relative error and depth relative error for the shown view.}
    \label{fig:supp_depth}
\end{figure*}

\cref{fig:supp_depth} shows four more scenes with four input views.
% The webpage in the supplementary archive shows  further reconstructions in 3D.
Further interactive 3D reconstructions are available on our project page: \url{https://gen-map.github.io}.

\section{Depth Decoding}
\label{sec:supp_vae_qual}

\begin{figure}[H]
    \centering
    \includegraphics[width=\columnwidth]{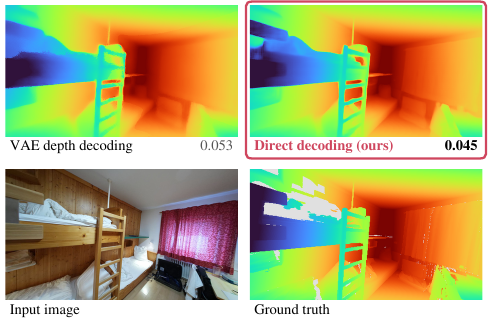}
    \caption{\textbf{VAE depth decoding versus direct geometric decoding.}
    Direct decoding better preserves object boundaries and reduces depth error.
    Both variants use Wan 1.3B. Relative errors are measured over the full view.}
    \label{fig:supp_vae}
\end{figure}

\cref{fig:supp_vae} provides a qualitative comparison of VAE decoding and direct geometric decoding, complementing the Wan 1.3B decoding ablation in the main paper.
In this example, VAE decoding blurs object boundaries, while our direct geometric decoder better preserves the outlines of the bed frame and ladder and yields lower depth error.

%------------------------------------------------------------------------
\section{Training Data Budget}
\label{sec:supp_data}

\cref{tab:supp_data} reports the cumulative training images and multi-view samples seen by \ours{} and MapAnything (Apache), which use the same six datasets.
For MapAnything, we calculate these counts from the released version 1.1 training scripts, corresponding to the checkpoint evaluated in the main paper.
Its training uses 64 GPUs over three stages: 100 epochs with 2--4 views, 60 epochs with 2--24 views, and 30 epochs with 2--24 views in which only the heads are trained using the confidence loss.
The first two stages, which train the full network, process $16.2\times$ as many images and $10.0\times$ as many view sets as our model; including the head-only stage increases these ratios to $19.2\times$ and $10.8\times$, respectively.
Despite this substantially smaller reconstruction training data budget, \ours{} reduces average pointmap relative error by over 30\% in both two- and four-view reconstruction.

\begin{table}[t]
    \centering
    \caption{\textbf{Reconstruction training data budget.}
    Totals are estimated over all epochs from the average numbers of multi-view samples (sets) and images per batch.
    Using the same six datasets, \ours{} sees $16.2\times$ fewer images and $10.0\times$ fewer view sets than MapAnything (Apache) during its full-network training stages (1--2), while reducing average pointmap error by over 30\%.}
    \label{tab:supp_data}
    \footnotesize
    \setlength{\tabcolsep}{4pt}
    \begin{tabular}{@{}lcrrr@{}}
        \toprule
        & Views & Epochs & Sets & Images \\
        \midrule
        \textbf{\ours} (ours) & 2--4 & -- & 29.8M & 64.5M \\
        \midrule
        \multicolumn{5}{@{}l}{\textit{MapAnything (Apache)}} \\
        Stage 1 & 2--4 & 100 & 251.3M & 695.8M \\
        Stage 2 & 2--24 & 60 & 46.4M & 350.9M \\
        Stage 3 (heads only) & 2--24 & 30 & 23.8M & 190.2M \\
        \cmidrule(l){2-5}
        Stages 1--2 & & 160 & 297.7M & 1{,}046.7M \\
        \quad ratio to ours & & & $10.0\times$ & $16.2\times$ \\
        All stages & & 190 & 321.5M & 1{,}236.9M \\
        \quad ratio to ours & & & $10.8\times$ & $19.2\times$ \\
        \bottomrule
    \end{tabular}
\end{table}

%------------------------------------------------------------------------
\section{Inference Latency}
\label{sec:supp_latency}

\begin{figure*}[t]
    \centering
    \includegraphics[width=\textwidth]{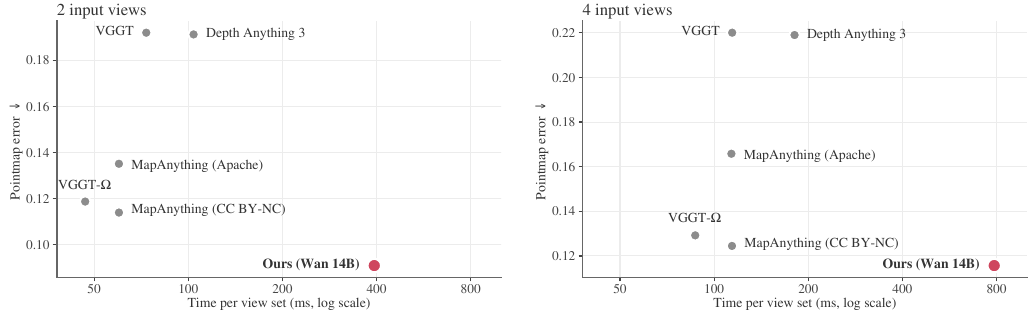}
    \caption{\textbf{Accuracy against inference time.} Benchmark pointmap relative error (average over ScanNet++ v2, TartanAirV2-WB and ETH3D) against the time of one forward pass per view set on one RTX 6000 Ada GPU.}
    \label{fig:supp_latency}
\end{figure*}

\begin{figure*}[t]
    \centering
    \includegraphics[width=\textwidth]{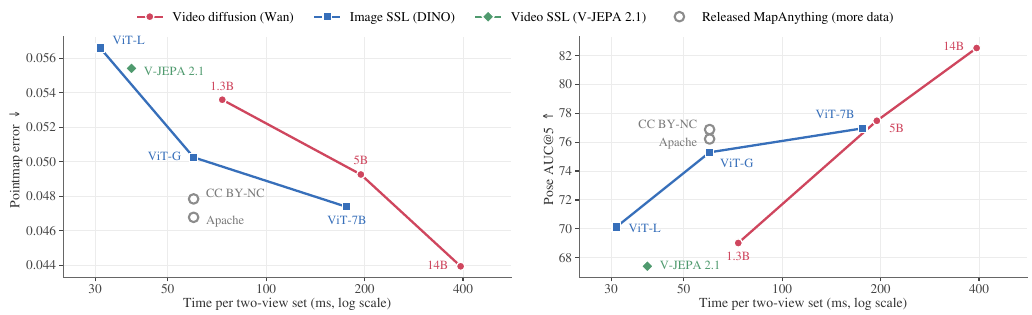}
    \caption{\textbf{Accuracy against inference time in the backbone study.} Pointmap relative error (left) and pose AUC@5 (right) on ScanNet++ v2 (4,000 two-view sets) against the time of one forward pass per two-view set on one RTX 6000 Ada GPU. The released MapAnything models, trained on more data, are shown in gray.}
    \label{fig:supp_latency_backbones}
\end{figure*}

\cref{fig:supp_latency} and \cref{tab:supp_latency} compare the inference cost of the methods in the benchmark comparison of the main paper.
We time one forward pass per view set (batch size 1) on one NVIDIA RTX 6000 Ada GPU and report the median of 30 runs.
Each model is built and called as in the benchmark evaluation. 
\cref{fig:supp_latency_backbones} shows accuracy against inference time for all models of the backbone study.

\begin{table}[t]
    \centering
    \caption{\textbf{Inference time} per view set (batch size 1, median of 30 runs, one RTX 6000 Ada GPU). MapAnything with DINOv2 ViT-L (0.3B), DINOv3 7B and our Wan 1.3B and 5B models are those of the backbone study.}
    \label{tab:supp_latency}
    \footnotesize
    \setlength{\tabcolsep}{10pt}
    \begin{tabular}{@{}lcc@{}}
        \toprule
        & \multicolumn{2}{c}{Time (ms)} \\
        \cmidrule(lr){2-3}
        Method & 2 views & 4 views \\
        \midrule
        VGGT~\cite{wang2025vggt} & 73 & 114 \\
        VGGT-$\Omega$~\cite{wang2026vggt-omega} & 47 & 87 \\
        Depth Anything 3~\cite{lin2025depth} & 104 & 181 \\
        MapAnything~\cite{keetha2026mapanything} & 60 & 114 \\
        MapAnything, DINOv2 ViT-L & 31 & 53 \\
        MapAnything, DINOv3 7B & 177 & 340 \\
        \midrule
        Our architecture, V-JEPA 2.1 & 39 & 68 \\
        Ours, Wan 1.3B & 73 & 142 \\
        Ours, Wan 5B, 144 tokens & 76 & 120 \\
        Ours, Wan 5B, 576 tokens & 195 & 390 \\
        \textbf{\ours} (Wan 14B) & 393 & 786 \\
        \bottomrule
    \end{tabular}
\end{table}

%------------------------------------------------------------------------
\section{Training Objective}
\label{sec:supp_loss}

We use MapAnything's objective~\cite{keetha2026mapanything} unchanged.
Predictions are divided by the predicted scale, $\tilde{X} = X / s$, and both $\tilde{X}$ and the ground truth $\bar{X}$ are normalized by their mean distance to the origin over valid pixels, $z(\cdot)$; camera-frame points, depth and translation share these factors.
Dense quantities $Y \in \{X, X^{\text{cam}}, D\}$ are compared in log space, $f(\mathbf{x}) = \tfrac{\mathbf{x}}{\|\mathbf{x}\|}\log(1+\|\mathbf{x}\|)$, with the robust loss $\rho$ of~\cite{barron2019general}, $\ell_Y = \rho\big(f(\hat{Y}) - f(\bar{Y})\big)$.
Rays, translation and rotation use $\rho$ directly, with $\mathcal{L}_{\mathbf{q}} = \min_{\pm}\rho(\mathbf{q} \pm \bar{\mathbf{q}})$ for unit quaternions.
On metric datasets the scale is supervised as
\begin{equation}
  \mathcal{L}_s = \rho\Big(f\big(s\, z(\mathrm{sg}[\tilde{X}])\big) - f\big(z(\bar{X})\big)\Big),
\end{equation}
where the stop-gradient $\mathrm{sg}[\cdot]$ confines this term to $s$.
The world-frame pointmap loss is confidence-weighted~\cite{wang2024dust3r}, $\mathcal{L}_X = \sum C\,\ell_X - \beta \log C$ with $C = 1 + \exp(\gamma)$, and on real data the 5\% of pixels with the highest error are excluded from the camera-frame point and depth terms. The total loss is
\begin{equation}
\begin{aligned}
  \mathcal{L} = {} & \mathcal{L}_X
  + 0.1\big(\mathcal{L}_{X^{\text{cam}}} + \mathcal{L}_D + \mathcal{L}_{\text{ray}}
  + \mathcal{L}_{\mathbf{q}} + \mathcal{L}_{\mathbf{t}} + \mathcal{L}_s\big) \\
  & + 0.3\big(\mathcal{L}_{\text{normal}} + \mathcal{L}_{\text{GM}}\big)
    + 0.03\,\mathrm{BCE}(M, \bar{M}),
\end{aligned}
\end{equation}
where the normal and depth-gradient-matching terms apply to synthetic data only and $M$ is the non-ambiguous mask.

%------------------------------------------------------------------------
\section{Implementation Details}
\label{sec:supp_impl}

\subsection{Backbone configurations}
\label{sec:supp_config}

\cref{tab:supp_config} lists the video backbones. All three use 576 tokens per $512{\times}288$ view. For Wan2.2-TI2V-5B, whose VAE has a spatial stride of 16, we upsample each view 2$\times$ (bicubic) to $1024{\times}576$ before the VAE and keep the pretrained $1{\times}2{\times}2$ patch embedding. Each token then covers four latent cells and the same $16{\times}16$ input pixels as in the other two models, and the dense head predicts at $512{\times}288$.

The folded-patch alternative in the token ablation keeps the $512{\times}288$ input and replaces the patch embedding by a $1{\times}1{\times}1$ kernel whose weights are the sum of the four pretrained taps. 

\begin{table}[t]
    \centering
    \caption{\textbf{Video backbone configurations.}}
    \label{tab:supp_config}
    \footnotesize
    \setlength{\tabcolsep}{3pt}
    \resizebox{\columnwidth}{!}{
    \begin{tabular}{@{}lccc@{}}
        \toprule
        & Wan2.1-T2V-1.3B & Wan2.2-TI2V-5B & Wan2.1-T2V-14B \\
        \midrule
        Blocks $\times$ width & $30 \times 1536$ & $30 \times 3072$ & $40 \times 5120$ \\
        VAE stride / channels & 8 / 16 & 16 / 48 & 8 / 16 \\
        VAE input & $512{\times}288$ & $1024{\times}576$ (upsampled) & $512{\times}288$ \\
        DiT patch & $1{\times}2{\times}2$ & $1{\times}2{\times}2$ & $1{\times}2{\times}2$ \\
        Tokens per view & 576 & 576 & 576 \\
        DPT taps & 5, 14, 21, 29 & 5, 14, 21, 29 & 7, 19, 29, 39 \\
        Adaptation & full & full & LoRA $r{=}256$ \\
        Learning rate & $10^{-4}$ & $10^{-4}$ & $10^{-4}$ \\
        \bottomrule
    \end{tabular}
    }
\end{table}

\subsection{DINO and V-JEPA backbones}
\label{sec:supp_baselines}

\paragraph{DINOv2.} The DINOv2 ViT-L and ViT-G models follow MapAnything's architecture and training recipe exactly. ViT-G is the configuration of the released MapAnything models.

\paragraph{DINOv3 ViT-7B.} We keep the same recipe and learning rates, and split ViT-7B as MapAnything splits ViT-G. The first 24 of its 40 blocks encode each view. The last 16 blocks initialize the 16 layers of MapAnything's multi-view transformer, which alternates frame-wise and global attention. DINOv3 encodes positions with 2D RoPE rather than a learned embedding, so we keep its RoPE in the encoder and in the frame-wise attention layers. As in MapAnything, global attention has no positional encoding. 

\paragraph{V-JEPA 2.1.} V-JEPA 2.1 ViT-g (1B parameters, $40 \times 1408$) takes the place of the DiT in our architecture, with the same camera and scale tokens, heads and loss. The DPT head reads blocks 9, 19, 29 and 39, each through the layer norm that V-JEPA 2.1 pretrains at that depth. V-JEPA works on RGB pixels and has no VAE. Its patch embedding spans two frames ($2{\times}16{\times}16$ pixels), so we repeat each view to form a two-frame static clip: each view becomes one slice of tokens, and the temporal patching never merges two views. A $512{\times}288$ view also gives 576 tokens. The whole network is fine-tuned with the same settings as our 1.3B model.

\subsection{Optimization}
\label{sec:supp_optim}

All models use AdamW, bf16 mixed precision, gradient clipping at 1.0, gradient checkpointing, 5 warmup epochs and half-cycle cosine decay. 

\subsection{Training of the full model}
\label{sec:supp_full_training}

The six-dataset model (14B) is trained in stages that grow the data and the number of views. We first train with two views on ScanNet++ v2, then add the other five datasets, still with two views. We then train on all six datasets with 2--4 views per sample. All stages use the settings of the 14B model above: LoRA of rank 256, a learning rate of $10^{-4}$, 24 images per GPU on 8 GPUs and half-cycle cosine decay, with a one-epoch warmup after the first stage. 

\subsection{Training compute}
\label{sec:supp_compute}

The main paper compares accuracy at equal training compute, counted as the FLOPs of the backbone for each two-view training sample. A forward pass costs two FLOPs per weight and token in all projections and feed-forward layers, plus the attention products; the backward pass costs twice the forward pass for trained weights and once for frozen weights, plus the LoRA adapters. 
For the Wan models we include the cross-attention to the empty-prompt context. Heads, the frozen VAE and the recomputation of gradient checkpointing are excluded. 
This gives 10.1, 33.9 and 68.1 TFLOPs per sample for Wan 1.3B, 5B and 14B, and 11.6 and 48.4 TFLOPs for MapAnything with DINOv2 ViT-G and DINOv3 7B. Over 50 epochs of 140K samples, Wan 14B thus uses 477 EFLOPs and DINOv3 7B 339 EFLOPs.

\end{document}